\documentclass[pdflatex,sn-mathphys-num]{sn-jnl}

\usepackage{graphicx}%
\usepackage{multirow}%
\usepackage{amsmath,amssymb,amsfonts}%
\usepackage{amsthm}%
\usepackage{mathrsfs}%
\usepackage[title]{appendix}%
\usepackage{xcolor,colortbl}%
\usepackage{textcomp}%
\usepackage{manyfoot}%
\usepackage{booktabs}%
\usepackage{algorithm}%
\usepackage{algorithmicx}%
\usepackage{algpseudocode}%
\usepackage{listings}%

\usepackage{comment}
\usepackage{pdfpages}

\usepackage{tabularx}
\usepackage{rotating}

\def\rot{\rotatebox}

\begin{document}

\title[Reasoning about Human Behaviour in Robotic Systems]{\centering Reasoning about Human Behaviour \\ in Robotic Systems}


\author*[1]{\fnm{Holly} \sur{Hendry}}\email{holly.hendry@york.ac.uk}

\author[1]{\fnm{Ana} \sur{Cavalcanti}}\email{ana.cavalcanti@york.ac.uk}
\equalcont{These authors contributed equally to this work.}

\author[2]{\fnm{Cade} \sur{McCall}}\email{cade.mccall@york.ac.uk}
\equalcont{These authors contributed equally to this work.}

\author[3]{\fnm{Mark} \sur{Chattington}}\email{mark.chattington@thales.com}
\equalcont{These authors contributed equally to this work.}

\affil*[1]{\orgdiv{Department of Computer Science}, \orgname{University of York}, \orgaddress{
\postcode{YO10 5GH}, \country{UK}}}

\affil[2]{\orgdiv{Department of Psychology}, \orgname{University of York}, \orgaddress{
\postcode{YO10 5DD}, \country{UK}}}

\affil[3]{\orgdiv{Technology and Innovation}, \orgname{Thales Research}, \orgaddress{\city{Reading}, \postcode{RG2 6GF}, \country{UK}}}


\abstract{
Designing and verifying robotic systems that interact with humans raises many challenges, varying from hardware development through to predicting human behaviour. Given the diversity and variety of applications currently under development, the feasibility of a general and effective design-and-verification approach that considers human-robot interaction is unclear. Existing approaches rely on expertise of mathematical notations that most roboticists and human-factors engineers do not have.  In this paper, we present the results of our research on a notation that can be convenient for industry adoption. Through a study of the literature, we have identified UML sequence diagrams as a potential basis for that notation given their usability and applicability. Moreover, we have looked towards industry to identify approaches currently used and their commonalities. We have conducted semi-structured interviews of 14 industry professionals across a variety of sectors and job roles. By applying content analysis, we have identified processes, tools, standards, and the human traits considered in industry during design. Thematic analysis of the interview scripts has revealed that a notation that facilitates communication between all those involved in the design is crucial. From these results, we derive requirements that can be used to inform the definition of a notation to support human-robot interaction design and verification.

}


\maketitle

\section{Introduction}\label{sec1}

Robotic systems that interact with humans are inherently safety critical and their trustworthiness needs to be established. Deploying critical systems requires confidence in key properties, and so effective verification is essential. Existing methods for design and verification of robotic systems are as diverse as the applications of those systems.  Formal verification, in particular, increases confidence via mathematical proof that a design satisfies defined properties, complementing simulation and testing. 

The investigation reported in this article has identified requirements for a notation that (a)~is palatable to practitioners; (b)~is acceptable to industry; and (c)~can support a design-and-verification approach for robotics systems with human-in-the-loop~(HITL). The results are agnostic to specific areas of application of robotics. 


Robotic-system design is complex by nature, requiring input from not only software and hardware engineers, but also from those with knowledge of human behaviour. This is essential to enable, and take advantage of, a shared understanding of the expected human interaction within the system. We focus our research on a notation through which these specialists can contribute their knowledge directly, without the need to rely on experts in formal notations and verification. 

Prior to undertaking this research, we have identified that the use of leading approaches to formal verification with humans-in-the-loop - Ivy\footnote{IVY: http://ivy.di.uminho.pt/}, CIRCUS\footnote{CIRCUS: https://www. irit.fr/recherches/ICS/softwares/circus/}, PVSio-web\footnote{PVSioweb: http://www.pvsioweb.org} -  requires expert knowledge on mathematical notations to model software and enable formal verification. The requirement for mathematical expertise, however, is a barrier to usability. To enable modelling of human-robot interaction~(HRI) in a way that supports formal verification and is accessible to various stakeholders involved in development, a different notation is needed.

Requirements for accessibility of the notation need to be defined alongside requirements for usability. The term ``accessibility" has a variety of meanings and often refers to ease of use or reach by people with a disability. Accessibility can, however, more generally be used to refer to how easy something is to obtain, use, understand, or appreciate.  Here, we use the term ``accessible notation" to refer to a notation that:~(a)~does not require extensive training prior to use, and (b)~is well documented for ease of understanding. In addition, we adopt ``usable notation" to mean a notation that:~(a)~is fit for its purpose, and (b)~provides a good user experience.

As accessibility and usability are user- and task-specific, to design a notation to satisfy these requirements necessitates knowledge of the user base~\cite{thimbleby1994} and the processes they follow in their work. This can be obtained through the research literature and user-needs analysis~(UNA). Here we report the results of a UNA conducted to understand the profile of the users and the tasks they undertake when applying existing design processes for human-robot interaction in industry.

The UML~\cite{iso19505} notation for sequence diagrams provides an ideal starting point for the study and analysis, due to its ISO standardisation and popularity of use. 
So, during the UNA, we have explored the applicability of UML sequence diagrams within the context of human-robot interaction design. 

Our UNA has consisted of interviewing 14 industry professionals on the processes, tools, and standards they use during design. We have also investigated how human traits are considered in the design process. Content analysis of the interview scripts has identified numerous processes, tools, standards, and traits. Thematic analysis has brought all of this together under the overarching topic of communication. 

As a result of our literature review and UNA, we have derived 16 requirements for a notation for design and verification of human-robot interaction that supports cooperation among all relevant professionals. 

In this article we first describe related works~(Section~\ref{sec:related_work}), and then derive the gaps in design and verification techniques for HRI through a review of the literature~(Section~\ref{sec:lit_review}) and expert interviews~(Section~\ref{sec:interviews}). We then present the results of the UNA based on the outcome of the interviews~(Section~\ref{sec:results}) and discuss our findings~(Section~\ref{sec:discussion}). We conclude with the requirements of a notation for modelling expected user behaviour~(Section~\ref{sec:conclusions}).

\section{Related work}
\label{sec:related_work}

There are not many studies reported in the literature that are similar to ours.  There are qualitative studies of industrial practice in the development of  autonomous systems concerned with system testing with no human stakeholders involved~\cite{araujo2023}, with product innovation~\cite{szutowski2019}, and with design principles for industry 4.0~\cite{hermann2016}.
In this section, we cover a few works that are more closely related to ours in that they are concerned with approaches used in industry to handle the impact of human behaviour on the design and verification of mobile and autonomous robotic systems. 






Emad's \cite{emad2023} qualitative study identified both what and how training would need to be undertaken during the introduction of autonomous marine vehicles. The outcome of this research 
indicates an interesting interdependence between training and the design of the system itself, as the system design may be reliant on expectations from the user dictated during training, and the training is dependent upon the design of the system. So, expectations of human behaviour cannot just be defined during training for use of autonomous systems as these expectations influence, and are influenced by, the system design. Human interaction modelling is needed in the design process, as is early, continuous, and cheap verification for HITL robots.

Fisher et al. \cite{fisher2021} outline a roadmap for the development of a regulatory framework for reliable autonomous systems, through an exploration into available verification techniques and the identification of challenges present for researchers, engineers, and regulators. The verification techniques identified - model checking, theorem proving, runtime verification, static analysis, and software testing - each have strengths and weaknesses in the field of automation. These weaknesses indicate that an ideal verification technique does not exist, and this is only exacerbated by the challenges Fisher et al identifies with regards to systems with human-robot interaction. 

Fisher et al. separate the challenge of designing systems that work well with humans from that of designing reliable systems with human involvement. The former is attributed as a HCI research challenge, with the latter being open and in relation to verification. To establish reliability of an autonomous system with human interaction, the authors indicate that ``there is a need to model the capabilities and attitudes (e.g., goals, beliefs) of the humans''~\cite{fisher2021}. This is a point of view we share. 

Next, we summarise progress already made using UML sequence diagrams. 

\section{Use of UML sequence diagrams}
\label{sec:lit_review}

The usability and accessibility of UML and, more specifically, of the (UML) sequence diagram notation, for human-behaviour modelling and for verification is discussed in this section through an overview of the literature. After describing work on the usability of UML~(Section~\ref{subsec:uml}) and UML sequence diagrams~(Section~\ref{subsec:usability_sd}), research into existing methods for formally verifying sequence diagrams is summarised~(Section~\ref{subsec:fv_sd}). Finally, Section~\ref{subsec:summary}, summarises our findings, setting the scene for our UNA. 

\subsection{Usability of UML} 
\label{subsec:uml}

The use of UML, or its derivatives such as SysML~(System Modelling Language)~\cite{iso19514}, has been explored as a solution for modelling by stakeholders across the robotic development life cycle.  Employing SysML models for human-centred design, Watson \cite{watson2017} demonstrate improved communication and understanding between human-factors engineers and system engineers during design, resulting in reduced development costs and achieving and maintaining human-system interaction effectiveness.

Guiochet \cite{guiochet2005} use UML diagrams for risk analysis. The authors show how the diagrams assist designers to describe system tasks to other developers.

In human-system integration for cyber-physical production systems~\cite{graler2021}, of which robots is an example, SysML models~(including sequence diagrams) comprise part of a design approach. They provide systems engineers with a method to consider individual workers, with predefined capabilities, in their models to optimise their assignments. 

With regards to software~\cite{ozkaya2016}, architects have used UML for its ability to model high and low-level systems with ease, in terms of both learning and use. 

In each case, the use of UML has facilitated better communication between those with diverse knowledge and across the development life cycle.

UML is considered the most commonly used modelling language and is a notation mastered by most practitioners who model technical systems \cite{pfister2014, petrausch2016}. It has a complete graphical notation, and partial textual notation. 
Graphical notations tend to have a higher likeability than textual notations based partially on the gratification gained through `playing' with the layout~\cite{petre1995}. This likeability is a compelling motivator for the use of graphical notations that describe systems in an abstract and high-level manner and ease usability for even experienced programmers~\cite{myers1990}. Textual notations on the other hand, offer an advantage in usability through their conciseness, which often results in the ability to perform faster editing of models~\cite{petrausch2016}.

\subsection{Usability of sequence diagrams} 
\label{subsec:usability_sd}

Sequence diagrams, also known as interaction diagrams, are used to describe (scenarios of) interactions between actors in a process over time. These interactions are captured as messages and data passed between the actors. 

The use of scenarios is a practice in user-centric design in which the future use of a system, by humans, is considered at an early stage in the design process \cite{Carroll1999}. Scenarios are employed in software development to allow designers to specify, and understand the relation between, system behaviours and user requirements. Additionally, user stories can be employed for scenario-based risk analysis \cite{guiochet2005} and scenario-based testing of robotic systems \cite{jan2026} Due to their similarities in content, work has been undertaken to automatically convert user scenarios into sequence diagrams \cite{morikawa2018transformation, alashqar2021}.

Sequence diagrams have been employed in a range of fields and applications from the system safety \cite{JAPS2021187}, aerospace \cite{gaeta2015}, test-case generation \cite{swain2010test}, and even in training manuals \cite{stripe}. The variety of fields in which sequence diagrams are employed demonstrates their ease of use, accessibility, for various stakeholders in the software development lifecycle.

\begin{figure}
    \centering
    \includegraphics[width=0.25\linewidth]{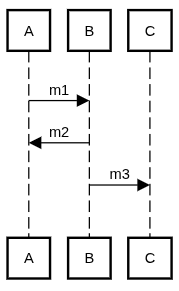}
    \caption{A simple sequence diagram demonstrating messages in a lifeline}
    \label{fig:sd}
\end{figure}

The modelling and verification of robotic systems, especially those operating in critical situations, often necessitates the consideration of time. Sequence diagrams have a secondary notation, hidden dependencies in the relations between components \cite{green1990, blackwell2001}, in the form of implicit temporal information. The reading of sequential tasks, down the lifelines in a diagram, demonstrates this temporal information. For example, reading down the lifeline of $B$, in Figure~\ref{fig:sd}, specifies the sequential ordering of the diagram as message $m1$, followed by message $m2$ and, finally, message $m3$.  This feature of sequence diagrams, alongside the available timed constructs, enhances the usability of the notation for modelling of human-robot interaction.

As part of the UML notation, sequence diagrams have an ISO standard to facilitate the creation and communication of standardised models for use in a variety of purposes by a range of professionals \cite{iso19505}. This standardisation and documentation increase the ease of use for sequence diagrams by providing a global reference point.


To enable formal verification, however, any notation must have mathematical foundations. Works in this line are discussed in the next section. 


\subsection{Formal verification with sequence diagrams} 
\label{subsec:fv_sd}

Model checking has been the approach most used for formal verification based on sequence diagrams; it is the subject of several research strands~\cite{lima2009, cunha2011, nascimento2009, santos2015, minhas2015, jacobs2015, kaizu2013, dan2010, chen2020, Shen2011, chen2011, graw2004}. 

In this section we discuss these approaches and their applicability to our purpose of verifying robotic systems with humans in the loop.  
Each approach, summarised in Table~\ref{tab:ver_sd}, has been studied considering the following aspects, which are key to accessibility and usability of the formal verification approach by roboticists. 
\begin{itemize}
    \item \emph{Verification notation}: into which the sequence diagram is transformed to enable formal verification; 
    \item \emph{Automatic generation}: of the verification notation from the sequence diagram;
    \item \emph{Verification method}: utilised alongside the tool applied;
    \item \emph{Time}: whether time properties can be captured or proved. 
\end{itemize}

\begin{table*}[ht]
\rowcolors{2}{white}{lightgray!80!white!30}
\begin{tabular}{p{0.23\linewidth} | p{0.15\linewidth} | p{0.16\linewidth} | p{0.25\linewidth}| p{0.06\linewidth} }
\hline
\textbf{Research Strand} &
  \textbf{Verification Notation} &
  \textbf{Automatic Generation} &
  \textbf{Verification Method} &
  \textbf{Time} \\ \hline
  Lima et al. \cite{lima2009} &
  PROMELA &
  Yes &
  Model checking, SPIN &
  No
  \\
  Zafar \cite{zafar2016} &
  Z &
  No &
  Theorem Proving, Z/Eves &
  No
  \\ 
  Chen et al. \cite{chen2020} &
  CCSL &
  Yes &
  Consistency checking &
  Yes 
  \\ 
  Cunha et al. \cite{cunha2011}, Saputra et al. \cite{saputra2014} &
  Petri nets &
  Yes &
  Model checking, SMV &
  No 
  \\
  Nascimento et al. \cite{nascimento2009} &
  Timed Automata &
  Yes &
  Model checking, UPPAAL &
  No 
  \\
  Shen et al. \cite{Shen2011}, Muram et al. \cite{muram2016} &
  NuSMV Modules and LTL &
  Yes, No &
  Model checking, NuSMV &
  No 
  \\
  Santos \cite{santos2015} &
  FSM and CTL &
  Yes &
  Model checking, NuSMV &
  No 
  \\
  Jacobs and Simpson \cite{jacobs2015} &
  CSP &
  No &
  Model checking, FDR &
  No
  \\
  Haga \cite{haga2022}, Huzar and Walkowiak \cite{huzar2012} & 
  Transition Graphs &
  No, Yes & 
  Consistency checking &
  No, Yes 
  \\ 
  Graw and Hermann \cite{graw2004} & 
  cTLA &
  No & 
  Temporal Logic Checker &
  No 
  \\\hline
\end{tabular}
\caption{\label{tab:ver_sd} Existing research strands on formal verification of sequence diagrams}
\end{table*}

Lima et al.~\cite{lima2009} created a methodology for the automatic generation of PROMELA models from sequence diagrams to be verified via model-checking using SPIN~\cite{holzmann2011}.  Verification in that work focuses on the interactions between actors, achieved through the writing of LTL~(Linear Temporal Logic) properties about the send/receive events linked to the sources and destinations of messages. An example of one of these properties relates to their ATM use case:~users cannot submit requests should their PIN or card be invalid and as such no receive events should be detected after this validation is complete. 

Zafar \cite{zafar2016} also use an ATM use case to define an approach for manual conversion of sequence diagrams into the Z~\cite{WD96} notation. The  goal is to  eventually support automatic translation. The supported UML constructs are reduced in their definitions for tractability in the translation of diagrams into Z. Constructs handling system flow, such as Strict and Parallel, and time are not considered in this approach, although they are needed for robotic-system modelling.

Chen et al.~\cite{chen2020} focus on verifying the consistency of various sequence diagrams. The use case is the creation of sequence diagrams for safety-critical systems, with each requirement represented by a different diagram. This work enables modelling of time within the diagrams as a nondeterministic interval, defined by a UML DurationConstraint. However, Chen et al. do not support deterministic intervals, infinite loops, nor nondeterministic choice. The consistency of their CCSL (Clock Constraint Specification Language) models~\cite{Mal08}, automatically generated from the sequence diagrams, is proved by undertaking schedule analysis based consistency checking. The focus is on correctness due to the possibility of converting the CCSL models to SMT~(Satisfiability Modulo Theories), 
and as such enabling model checking and theorem proving through SMT-solvers such as Z3~\cite{zhang2016}. Another option is to convert the CCSL models to PROMELA models and use SPIN~\cite{yin2011} as done by Lima et al. \cite{lima2009}.

The SMT-solver Zot~\cite{zot} is used by Baresi et al.~\cite{baresi2014,baresi2017} within their tool for automatic verification of sequence diagrams. TRIO formulae, based on temporal logic, are specified to capture the semantics of each diagram. This approach uses special-purpose comments to add time constraints in sequence diagram models, using multiple constraints to represent a nondeterministic time. Strict sequencing, necessary for defining robotic system workflows, is a UML construct not considered in this approach.

Cunha et al.~\cite{cunha2011} use an XML representation of a sequence diagram \cite{jeng2002} in their automatic generation of Petri nets~\cite{Mur89} for use in model checking. This approach checks properties defined via a high-level property specification interface that can be automatically translated into CTL. The tool implemented generates the Petri nets in three formats, including specific state-machine models to be the input for SMV~(Symbolic Model Checker)~\cite{mcmillan1993}.
The Petri nets are combined with the CTL properties and run within their respective verification tools to prove the properties. This approach targets embedded systems and is demonstrated through an embedded control application~\cite{dinatale1994}. Notably, this approach does not use UML 2.0 and as such uses specifications of messages to approximate combined fragments \cite{jeng2002}.

Coloured Petri Nets~(CPN)~\cite{jensen1997} are used by Saputra et al.~\cite{saputra2014} to perform analysis on the liveness and fairness properties of a sequence diagram. The CPN model is obtained via manual translation. It does not consider the Strict, Weak Sequencing nor Parallel constructs meaning the flow of interactions in the CPN may not reflect that in the sequence diagram. Guards are not taken into consideration in the translation. 

As with Cunha, embedded systems are the focus of the approach proposed by Nascimento et al.~\cite{nascimento2009}.  In this work UML models are automatically converted to LTA~(Labeled Timed Automata), via an intermediary notation, for verification using UPPAAL~\cite{david2015}. 
Nascimento et al. require both UML class and sequence diagrams to create models in their intermediary-notation. Each class becomes a module, each lifeline a process, and each interaction fragment an InteractionGraph. These graphs, based upon UML activity diagrams, form the basis of the timed automata. This approach does not deal with combined fragments of UML 2.0 necessary for robotic system modelling.

Similar to Nascimento et al.~\cite{nascimento2009}, Chen and Zhenhua~\cite{chen2011}, and Gross and Smolka~\cite{grosu2005} use an automata-theoretic approach in their formalisation and verification of sequence diagrams. Grosu and Smolka utilise Büchi automaton; their translation technique is used to obtain separate automata for the negative fragments of the diagram, for safety refinement checks, and for the remainder of the diagram for liveness refinement checks. Each state within the automata includes a self loop on $\tau$ to represent the potential passage of time within a trace. Chen and Zhenhua define event deterministic finite automata and propositional projection temporal logic~(PPTL) from their UML 2.0 sequence diagrams. In that work, PPTL properties of a library system have been proven by model checking using SPIN, as with the approach of Lima \cite{lima2009}. 

Shen et al.~\cite{Shen2011} automatically translate sequence diagrams for verification using LTL properties and the NuSMV model checker~\cite{cimatti2002}. Diagrams are translated into both NuSMV modules and LTL formulas representing safety and consistency properties. Similarly, Muram et al. \cite{muram2016} support automatic translation to NuSMV modules and LTL formulas. Unlike Shen et al., Muram et al. define LTL formulas exclusively for consistency checks. Neither approach captures timed properties within the models. 

NuSMV is also used by Santos ~\cite{santos2015}, but this approach utilises CTL properties. This translation is automatic, taking the sequence diagram as an XMI file and converting it into a finite-state model before this is then translated into NuSMV modules. This approach can also take a UML state machine and an activity diagram as inputs. The finite-state model of each diagram is combined into a single model prior to its translation for use in NuSMV. Whilst Santos uses CTL in their examples, NuSMV accepts both CTL and LTL properties, as used in~\cite{Shen2011}, and as such the properties to prove can be manually defined in either notation. The UML constructs considered in this approach does not include Strict, which is key for defining sequential workflows. 

Li et al.~\cite{li2004} and Ejnioui~\cite{ejnioui2013} also formalise sequence diagrams through the use of state machines. Li et al. translate  diagrams to Finite-State Machines~(FSMs) for consistency checking against requirements, while Ejnioui et al. formalise sequence diagrams using Abstract State Machines~(ASMs)~\cite{börger2003}. Neither approach includes the modelling of time constraints nor formal verification of the diagrams with relation to properties.

Jacobs and Simpson~\cite{jacobs2015} and Kaizu et al.~\cite{kaizu2013} translate sequence diagrams to CSP for verification, with the latter completing the translation automatically. Both approaches use FDR traces refinement for consistency checking between diagrams, as with Li et al.~\cite{li2004}. Kaizu et al. \cite{kaizu2013} use this approach to check consistency between abstract and concrete system models, while Jacobs and Simpson \cite{jacobs2015} verify consistency between diagrams that have been iteratively refined during design. Both approaches support verification of properties of diagrams using FDR; this is also true for the  CSP-based approach defined by Dan~\cite{dan2010}. None of these approaches include modelling of time components and Kaizu et al's~\cite{kaizu2013} approach does not support data passing. 

Transition graphs are used by Haga et al.~\cite{haga2022} and Huzar and Walkowiak~\cite{huzar2012} to formalise sequence diagrams. Haga et al.~\cite{haga2022} apply the same transformation logic to both UML sequence and state machine diagrams to enable consistency checking. Huzar and Walkowiak~\cite{huzar2012} also employ consistency checking to ensure the same functionality is specified across multiple sequence diagrams. As this approach is defined for real-time system specification it includes the modelling of novel time constructs: clock instances, assignable to the send/receive events of messages, usable as time constraints within conditions of fragment guards. These approaches do not consider all UML combined fragments, and Haga et al.~\cite{haga2022} enforce a Strict flow on the entirety of the diagram.

Similar to Haga et al.~\cite{haga2022} and Huzar and Walkowiak~\cite{huzar2012}, Hammal~\cite{hammal2006} uses a lattice-like graph to record all traces within a sequence diagram; this can be unfolded into a transition system. Time constructs of UML are extracted from sequence diagrams and applied as both duration and time constraints on the generated graphs. Custom names for the Weak and Strict Sequencing constructs are defined, and the Loop construct is reduced through removal of the condition component of the guard.

Graw and Hermann \cite{graw2004} utilise compositional Temporal Logic of Actions~(cTLA)~\cite{hermann2000} to formalise statecharts and sequence diagrams. Such compositions of multiple UML diagrams were also used by Nascimento et al.~\cite{nascimento2009} and are a common approach in the literature for creating more comprehensive models~\cite{santos2015,haga2022,lano2009,askarpour2021}. The statically bound statecharts are composed with the sequence diagrams on their shared events. This composition is verified against the original diagrams through TLA-based logic deduction proof. As Graw and Hermann \cite{graw2004} use sequence diagrams to control the flow of communication between statechart events, only the Strict and Weak Sequencing constructs of UML are considered. 

\begin{sidewaystable}[h]
\resizebox{0.97\linewidth}{!}
{
\rowcolors{2}{white}{lightgray!80!white!30}
\begin{tabular}{p{0.12\linewidth}|p{0.042\linewidth}|p{0.075\linewidth}|c|c|c|c|c|c|c|c|c|c|c|c|c|c}
\hline
\textbf{Author}&\textbf{UML 2.0}&\textbf{Message}&\textbf{Time}&\textbf{Opt}&\textbf{Alt}&\textbf{Loop}&\textbf{Par}&\textbf{Seq}&\textbf{Str}&\textbf{Break}&\textbf{Neg}&\textbf{Crit}&\textbf{Ign}&\textbf{Con}&\textbf{Ass}&\textbf{Des}\\ \hline
Jacobs \& Simpson \cite{jacobs2015}&$\checkmark$&asynch, synch&&$\checkmark$&$\checkmark$&$\checkmark$&$\checkmark$&$\checkmark$&$\checkmark$&$\checkmark$&&&$\checkmark$&$\checkmark$&$\checkmark$&\\
Kaizu \cite{kaizu2013}&$\checkmark$&synch&&&&&&&&&&&&&&\\
Dan \cite{dan2010}&$\checkmark$&asynch, synch&&$\checkmark$&$\checkmark$&$\checkmark$&&&&$\checkmark$&&&&&&\\
Li et al. \cite{li2004}&&synch&&&&&&&&&&&&&&$\checkmark$\\
Ejnioui \cite{ejnioui2013}&$\checkmark$&asynch&&&&$\checkmark$&&&$\checkmark$&$\checkmark$&&&&&&\\
Santos \cite{santos2015}&$\checkmark$&unspecified&&$\checkmark$&$\checkmark$&$\checkmark$&$\checkmark$&&&&&&&&&\\
Grosu \& Smolka \cite{grosu2005}&$\checkmark$&asynch&$\checkmark$&$\checkmark$&$\checkmark$&$\checkmark$&$\checkmark$&$\checkmark$&$\checkmark$&&$\checkmark$&&&&&\\
Shen et al. \cite{Shen2011}&$\checkmark$&asynch, synch&&$\checkmark$&$\checkmark$&$\checkmark$&$\checkmark$&$\checkmark$&$\checkmark$&$\checkmark$&$\checkmark$&$\checkmark$&$\checkmark$&$\checkmark$&$\checkmark$&\\
Nascimento et al. \cite{nascimento2009}&$\checkmark$&asynch&&&&$\checkmark$&$\checkmark$&&&&&&&&&\\ 
Chen \& Zhenhua \cite{chen2011}&$\checkmark$&synch&&$\checkmark$&$\checkmark$&$\checkmark$&$\checkmark$&&$\checkmark$&$\checkmark$&&$\checkmark$&&&&\\
Jeng \& Lu \cite{jeng2002}&&asynch, synch&&$\star$&$\star$&$\star$&$\star$&&$\star$&&&&&&&\\
Graw \& Hermann \cite{graw2004}&$\checkmark$&unspecified&&&&&&$\checkmark$&$\checkmark$&&&&&&&\\
Zafar \cite{zafar2016}&$\checkmark$&asynch, synch&&$\checkmark$&$\checkmark$&$\checkmark$&&&&$\checkmark$&&&&&&\\
Saputra et al. \cite{saputra2014}&$\checkmark$&asynch&&$\checkmark$&$\checkmark$&$\checkmark$&&&&&&&&&&\\
Muram \cite{muram2016}&$\checkmark$&asynch, synch&&$\checkmark$&$\checkmark$&$\checkmark$&$\checkmark$&$\checkmark$&$\checkmark$&$\checkmark$&&&$\checkmark$&$\checkmark$&&\\
Chen et al. \cite{chen2020}&$\checkmark$&asynch, synch&$\checkmark$&&$\checkmark$&$\checkmark$&$\checkmark$&$\checkmark$&$\checkmark$&&$\checkmark$&&&&&$\checkmark$\\
Baresi et al. \cite{baresi2014, baresi2017}&$\checkmark$&asynch, synch&$\checkmark$&$\checkmark$&$\checkmark$&$\checkmark$&$\checkmark$&$\checkmark$&&$\checkmark$&&&&&&\\
Cunha et al. \cite{cunha2011}&&asynch, synch&&$\star$&&$\star$&$\star$&&$\star$&&&&&&&\\ 
Lima et al. \cite{lima2009}&$\checkmark$&asynch&&$\checkmark$&$\checkmark$&$\checkmark$&$\checkmark$&$\checkmark$&&$\checkmark$&&&&&&\\
Hammal \cite{hammal2006}&$\checkmark$&asynch&$\checkmark$&$\checkmark$&$\checkmark$&$\checkmark$&$\checkmark$&$\checkmark$&$\checkmark$&$\checkmark$&$\checkmark$&&&&&$\checkmark$\\
Haga et al.\cite{haga2022}&$\checkmark$&unspecified&&$\checkmark$&$\checkmark$&$\checkmark$&$\checkmark$&$\checkmark$&&$\checkmark$&&&&&&\\
Huzar \& Walkowiak \cite{huzar2012}&$\checkmark$&unspecified&$\checkmark$&&$\checkmark$&&$\checkmark$&&$\checkmark$&&$\checkmark$&&&&$\checkmark$&\\
\hline
\end{tabular}
}
\caption{\label{tab:fv_sd} UML constructs considered in existing research strands on formal verification of sequence diagrams}
\end{sidewaystable}

\subsection{Final Considerations} \label{subsec:summary}
In this section, we have presented ten strands of research, comprising 21 approaches, on formal verification of sequence diagrams. Tables~\ref{tab:ver_sd} and~\ref{tab:fv_sd} summarise our overview.  



Of the ten strands, eight enable automatic generation of a formal notation from UML sequence diagrams. This automation, aligning with the objectives of our notation, increases the usability of the approach by those without formal modelling knowledge, such as human-behaviour experts. Consequently, we have defined a requirement, \emph{requirement 2} in Table~\ref{tab:reqs}, for our accessible notation to have support for automatic translation into a formal notation.

Those strands that support modelling of time within the sequence diagram either do so via custom constructs, through using UML duration constructs, or modelling time implicitly. The latter of these does not support nondeterministic time specification. This is necessary when modelling human behaviour as humans are inherently nondeterministic and, as such, we can rarely, if ever, define an exact value for the expected amount of time for humans to complete a given task. Requirements \emph{6} and {7} are defined for this purpose. Another component not managed by the strands, which is non-standard in sequence diagrams but assists readbility, is the differentiation and identification of human, software and hardware lifelines. This distinction, \emph{requirement 8}, also ensures the notation further satisfies the "role expressiveness" component of the cognitive dimension framework: "the purpose of a component is readily inferred" \cite{green1990}.

Of the 21 approaches within the strands of research, two are concerned with UML rather than UML 2.0 and as such do not handle combined fragments. Sixteen do not cover time constructs, and one handles deterministic time only. Nineteen either do not consider all combined fragments needed for modelling robotic systems, summarised in Table~\ref{tab:fv_sd}, or provide them with definitions inconsistent with UML standards. As such, all 21 approaches have restrictions surrounding what UML components they accept. Kaizu et al. \cite{kaizu2013} have indicated that this was due to the need to constrain the complexity and breadth of UML to facilitate the writing of transformation rules. 

One approach, namely that of Shen et al.~\cite{Shen2011}, extends the UML syntax to make the loop construct more tractable by making it possible to specify the number of iterations. We have similarly defined a requirement, \emph{requirement 1} in Table~\ref{tab:reqs} to ensure conciseness and tractability of a notation to be used for design and verification of HRI.

Each of the strands considered in this section provides examples of their approach, either through case studies or smaller demonstrations of specific concepts. The presentation of paradigmatic examples, and consequent concretisation of concepts, increases usability of the notation \cite{green1990}, and so \emph{requirement 16} in Table~\ref{tab:reqs} encourages the proviso of examples with our notation.

\noindent
This analysis has informed our UNA by suggesting questions listed in the next section.

\paragraph{Open Questions} Our study of the literature has failed to provide answers to the questions below, which we have specified for further investigation.

\begin{itemize}
    \item What methods are used during the design of robotic systems with humans in the loop?
    \item What human behaviours are generally considered during robotic-system design?
    \item What tools are used to capture human behaviour in design?
    \item Are standards followed during design with regards to human behaviour?
    \item Is UML used in industrial robotic-system design?
\end{itemize}

\noindent%
The answers to these questions have been used to identify gaps in existing industrial design processes and, as such, inform the requirements of a notation for the accessible modelling and formal verification of human-robot interaction. These answers have been gained through the industrial interview study defined in the next section. 

\section{Expert Interviews}\label{sec:interviews}

To answer the open questions raised by the literature review, we have conducted interviews of experts in industry. These interviews have been conducted formally and analysed through content and thematic qualitative analysis as detailed in this section. An output of this analysis, the coded data, is available for access at \cite{HendryData}. The method employed for undertaking the content and thematic qualitative analysis is outlined next (Section \ref{subsec:interview_method}). Later, the results gained from the interviews are presented~(Section \ref{sec:results}) before they are thematically analysed and discussed in terms of requirements for a notation for HRI design~(Section \ref{sec:discussion}). 

\subsection{Method}\label{subsec:interview_method}
The method employed for undertaking the content and thematic qualitative analysis is outlined in this section. We detail the participants of the experiment~(Section \ref{subsubsec:interview_participants}), the procedure~(Section \ref{subsubsec:interview_procedure}), the analysis techniques~(Section \ref{subsubsec:interview_analysis}), and the threats to validity~(Section~\ref{subsubsec:threats}). 
\subsubsection{Participants}
\label{subsubsec:interview_participants}

Stakeholders have been identified to take part in an interview about their existing human-modelling, and potentially verification, processes during the design of robotic systems. These stakeholders have been identified based on their job titles and sectors and have been recruited via email. Participants (n=14) include a variety of adult professionals working at various stages in the development cycle of a robotic system. 

The professionals work in the following roles:~human-factors engineer~(n=2), user experience (UX) designer~(n=1), software engineer~(n=1), operator~(n=1), researcher~(n=1), manager or team leader~(n=4) and director~(n=4). The participants work at companies across various sectors such as nuclear~(n=3), defence~(n=1), ground transport~(n=1), medical~(n=1), manufacturing~(n=1), manipulation~(n=1), and the automotive industry (n=1). There are several participants whose role spans multiple sectors with a focus on autonomous systems~(n=4) or safety-critical systems~(n=1). All participants are based in either the UK or France. This study was proposed to and approved by the ethics committee of the University of York. 

\subsubsection{Procedure}
\label{subsubsec:interview_procedure}

Interviews have been conducted individually through online meetings hosted via various video-conferencing technologies. The interviews lasted between 20 and 60 minutes~(total=510 minutes). Prior to each interview, the participants were provided with digital documentation explaining the nature of the interviews, alongside an informed consent document. The content of the information sheet was explained at the start of the interviews and informed consent was acquired, including consent to audio record the interview. The experiment defined in this section, along with the documents used within the experiment, were submitted to the University of York Physical Science's Ethics Committee for approval prior to the experiment being conducted. 

The interviews were semi-structured and driven by a question set. Each participant was initially asked to share their job title and the sector in which they worked. This was taken to differentiate design processes used in the different stages of the robotic-development life cycle rather than to identify the participant. Participants were then asked to ``think about a recent experience you've had designing a new product or project and when and how did the role of humans come into that design process". When participants provided an example of a product or project on whose design they had worked, follow up questions were asked. These questions probed into the processes used, the tools employed in these processes, any standards followed, and any human behaviours considered during the design. Participants were also asked whether they believed anything was ``missing from the current process" to encourage conversation about other design mechanisms they may like to employ or have employed previously. 

Following the example-driven questions around design processes, participants were asked questions specific to the notation as indicated in Section~\ref{subsec:summary}. Should the information not have already been provided in a previous question, participants were asked whether they had ``ever worked with sequence or activity diagrams". Due to the naming for these diagrams being inconsistently used, a document containing an example of each was provided to the participants to increase the accuracy of the data obtained. Finally participants were asked whether they had ``any experience with UML". 

Participants were reminded after completion of their interview that any data provided would be made anonymous during transcription and were asked if they would like any specific data redacted. The audio recordings have been manually transcribed with references to names, companies, or projects that could identify the participant redacted. All data is stored against an identifier of the participants choosing, with only the participant retaining documentation of the identifier.

\subsubsection{Analysis}
\label{subsubsec:interview_analysis}

Due to the conversational nature of the interviews, participants often jumped between use cases with which they could explain their design processes. This meant the information provided could not be segmented by topic without potentially segmenting sentences also. As a result, the transcripts have been analysed in their entirety.

Both content~\cite{neuendorf2017} and thematic analysis~\cite{braun2006, braun2012} have been applied to the transcripts. For the content analysis, we have defined categories based on our open questions~(see Section~\ref{subsec:summary}) as they determine the information of interest in the transcripts. The transcripts have then been coded:~annotated with tags that identify useful or interesting statements. Each code is assigned to a category, and content analysis within these categories enables us to draw conclusions about the corresponding research questions. Thematic analysis has then been used in the identification of themes that connect the coded data across the categories. 

An NVivo \footnote{ NVivo: https://www.qsrinternational.com/ nvivo-qualitative-data-analysis-software} project has been created for the analysis of the interviews, with each transcription being entered as a new case. This tool provides a structured approach to qualitative analysis, enabling the definition and organisation of codes, application of these codes to transcripts, and the viewing of coded passages for analysis~(content and thematic, for instance). NVivo has been selected due to both the support for this structured approach and one of the investigators having prior experience with the tool. 

After the interviews were transcribed, the interviewer, based on the open questions, defined six categories for content analysis: ``Processes", ``Tools", ``Standards", ``Human Behaviours", ``UML" and ``Sequence/Activity Diagrams". Following this, the transcripts 
were coded, with new codes created as needed to indicate, for example, particular tools and methods. Some transcript fragments were given multiple codes; for example, if a participant mentions a tool they use for a particular design method, that reference is coded based on both the tool and the method.  

The categories were defined as codes, with any other codes being defined as sub-codes of these; for instance, ``Doors" is a subcode of ``Tools". After the initial coding, the codes were discussed between the authors. Following this, the 102 codes defined were reviewed, and commonalities were identified, in order to reduce and refine the codes. For instance, when multiple codes were related and each used infrequently, they were combined. These refined codes were then reapplied to the transcripts and reviewed to ensure they were applicable to their transcript fragments. This resulted in  83 codes for which there were 534 references that fell within the six categories. 

Content analysis was undertaken to summarise the methods, tools, standards and behaviours referenced during the interviews to answer the open questions associated with the categories. In addition, our content analysis sought to understand the motivations for choosing these methods, tools, standards, and behaviours for modelling, to identify gaps in current practice.  As noted, the work on content analysis has focused on a single category at a time. From this content analysis, the 83 codes labelling the references have been reduced further to 18 labels, including standards identified, and 18 codes.

Qualitative thematic analysis \cite{braun2006, braun2012} was then applied to determine any connections across the categories and codes. The themes derived have been used to identify further requirements for a notation. 

Next, we identify and mitigate possible threats to the validity of our research.

\subsubsection{Threats to Validity} 
\label{subsubsec:threats}

Potential threats to validity, and the ways in which we have mitigated or reduced risks associated with these threats, are discussed within this section. We consider separately threats to internal, external, and construct validity.
\\

\noindent \textbf{Internal Validity}\label{subsubsubsec:internal_validity} is concerned with the credibility of the research results, the main threat to which is bias from the researchers and the participants. 

Triangulation of data, from both a review of established literature and interviews of industry professionals, has been used to reduce the risk of bias arising from a single perspective. Whilst the literature review~(Section~\ref{sec:lit_review}) has focused on sequence diagrams, the open nature of the interviews has allowed the participants to talk about any processes and tools they used during design. Further literature research has been undertaken to understand any processes and tools spoken of during the interviews. 

The interview research undertaken has been exploratory, with open questions used to encourage interviewees to talk freely. These questions have been predefined and reviewed, by a team of academics and industry practitioners, to ensure that they were appropriate for gathering the desired information about design and verification practices for HRI. This review has mitigated the risks of acquiescence bias and leading-questions bias. Confirmation bias has been mitigated via the exploratory nature of this study and by having no priori hypothesis to confirm.

The aim for the interview study was to explore current practices in designing autonomous robotic systems and, as such, purposeful sampling has been used to gather participants within job roles and sectors relevant to this aim. To try and reduce selection bias, the participant selection has been arranged to ensure that no two interviewees worked in the same role for the same company. Our results have shown that interviewing people within the same company did not lead to redundant answers. Instead, we found a lack of universal approaches even within a company.

As there was a single researcher performing the interviews and initial analysis, data could have been misinterpreted during transcription and analysis. To mitigate this potential reviewer bias, reviews of the analysis were done individually and with three other researchers from multiple disciplines. A record and description of all codes has been created and reviewed regularly to ensure their clarity and appropriateness.  
\\

\noindent \textbf{External Validity}\label{subsubsubsec:external_validity}. The sample size used within this interview study is small (n=14), with participants limited to Western Europe, so the results obtained cannot be generalised globally. Participants nevertheless hold relevant industrial roles to maximise the chances that this research taps key industrial use cases. The spread of job roles and job sectors of the participants addresses the risk of over representation due to having multiple participants from the same company.  

With regards to reaching saturation of results, \cite{hennink2022} demonstrate that 9-17 interviews should be sufficient. The 14 interviews undertaken in this study show substantial repetition across participants when describing key aspects of their work relevant for our coding, suggesting the potential of saturation having been reached. Regardless, the variety present in participant responses highlights the many different design approaches used when humans and robots interact. The nature of this research, understanding techniques used in design for HRI, does not require, nor facilitate, saturation being reached to gain useful and usable results.
\\

\noindent \textbf{Construct Validity}\label{subsubsubsec:construct_validity}. The reliability of the results obtained from the interviews is dependent upon both the interviewees understanding the questions being asked of them and the interviewers understanding the responses provided by participants, without making assumptions about any areas of ambiguity in those responses.

With regards to the questions asked, because of the participants varied job roles and backgrounds, the terminology used in the interview questions could have been unfamiliar or misunderstood by the interviewees. In several instances the participants answered a question in a way contradictory to information they otherwise provided in the interview; this represented a misunderstanding of the questions and terminology. For instance, the terms ``design process" and ``human behaviours" have different meanings dependent upon field.  The interviewer was aware of the possibility of misunderstandings during the interview and then rephrased the questions as needed. The semi-structured nature of the interviews meant that adaptations could be made to ensure that all of our participants, regardless of background knowledge, fully understood the questions being asked of them during the interviews.

To ensure the results derived from the content and thematic analysis are reliable, the researchers need to understand both the context and the subtext of the transcripts, alongside the meaning behind each code, to ensure the transcript extracts are properly encoded. The researcher who has conducted the interviews then performed the initial encoding, ensuring consistency with the understanding of the transcript content. The codes used have then been discussed with further three multi-disciplinary researchers in the team to solidify their meaning. Following this, the encoded extracts have been checked against the new code definitions.
\\

Next, we discuss our contents analysis and the themes identified. 

\section{Results}
\label{sec:results}

During the interviews, 47 examples have been discussed by participants when explaining their design methods. These examples fall within 16 categories, including:~automotive, defence, ground transport, maritime, medical, and nuclear. This diversity is reflective of the variety of applications for mobile and autonomous robots. A range of methods, processes, notations, tools and standards have been mentioned as being used during design, alongside the ways in which humans are considered.

This section details the content analysis of the interviews with regards to:~processes, tools, standards, human behaviours considered, use of sequence or activity diagrams, and experience with UML. Through each section, the codes created during the analysis are referred to in italics, the codes are signified by bold font, and both can be found in Tables~\ref{tab:methods1}, \ref{tab:methods2}, \ref{tab:tools}, \ref{tab:standards}, and \ref{tab:behaviours}. 

\subsection{Processes}
\label{subsubsec:analysis_processes}

As mentioned, participants have been asked to think of a recent experience they had designing a new product or project and when and how the role of humans came into that design process. The responses were largely example driven with some participants providing examples from previous roles and companies alongside their current role.

\begin{figure}[ht]
\centering
\includegraphics[scale=0.7]{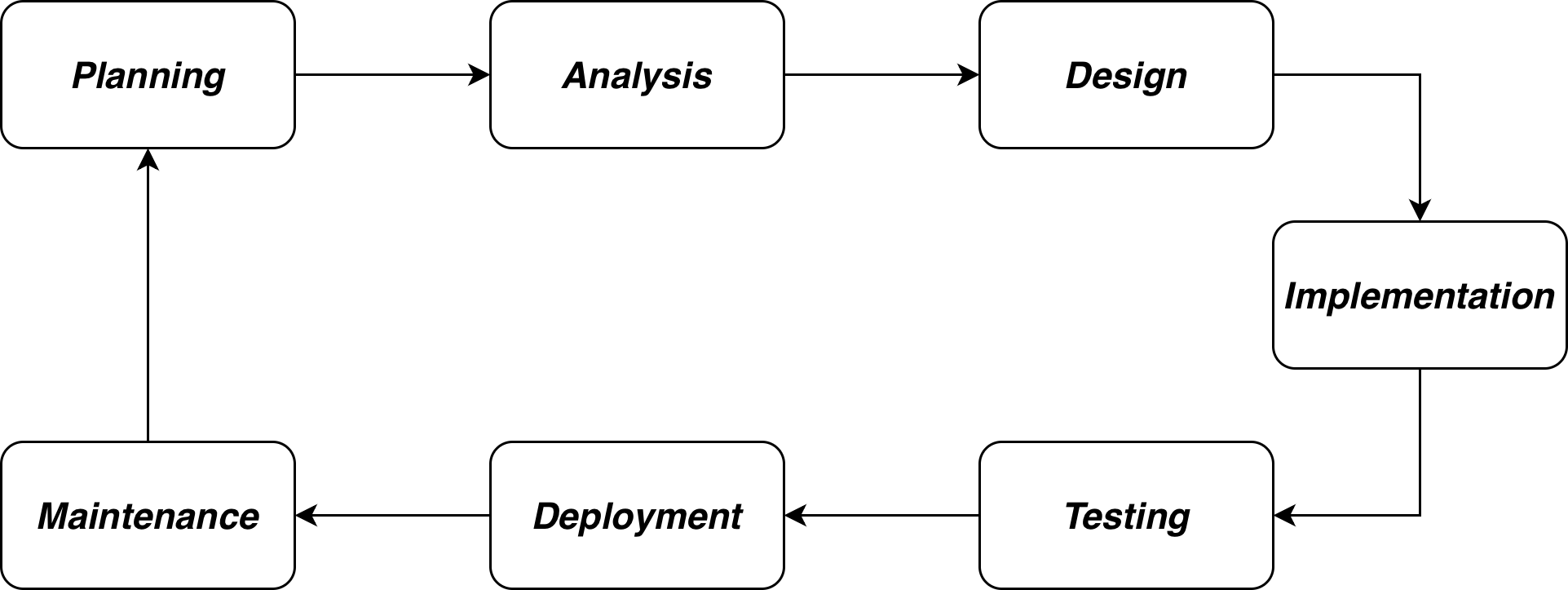}
\caption{Seven-stage development life cycle}
\label{fig:devcycle}
\end{figure}

Processes, notations, and methods used during design were all coded under the same category~(open question) and can be seen in Table~\ref{tab:methods1} and Table~\ref{tab:methods2}. There are 26 labels in total, spanning the development life cycle from the planning stage through to deployment and maintenance. The development life cycle used~(see Figure~\ref{fig:devcycle}) is based upon the ISO standards for both the software~\cite{iso12207} and system development~\cite{iso15288} life cycles. The stage of the development life cycle comprises the code for each method, with seven codes in total, clarifying the intended purpose of the method during development as referenced by the participants. 

A short summary for each of the labels is included within Table~\ref{tab:methods1} and Table~\ref{tab:methods2} under the heading "Explanation". 

Table~\ref{tab:methods1} and Table~\ref{tab:methods2} describe the codes~(under the heading ``Explanation"). 

Among the methods, \emph{Requirements} were discussed by 12 out of 14 participants and \emph{User Stories or Scenarios} by 10 out of 14. Both of these require an understanding of the human interacting with the system as well as the system itself. One participant using user stories and working with autonomous vehicles indicated that ``there’s a really interesting thing with user persona in traditional UX workshops, usually those are humans, but actually our vehicles, our robots, are essentially another persona". 

In order to model a robot as a persona, software and hardware developers need to participate in the UX workshops, in addition to the UX designers and human factors engineers who can model the traditional user persona. This emphasises the necessity for cooperation between various stakeholders in the development life cycle. Of the 26 methods discussed, the majority depend upon communication between those working at different stages of the development life cycle, or between designers and users. 

The use of \emph{User Stories or Scenarios}, by the majority of participants, is of further interest due to their alignment with UML sequence diagrams. As demonstrated through the automated generation of these diagrams, from \emph{User Stories or Scenarios}, using both rule-based and AI-generation techniques \cite{jahan2024,meryem2015,alyami2023,alashqar2021}.

\emph{Prototyping or Simulation}, \emph{Training}, \emph{User Feedback} and \emph{Assumptions} are other methods discussed by the majority of participants. These methods span the development cycle, with the exception of \textbf{planning}.

Participants were frequently referenced as making assumptions about how a human would interact with a system, or how that system would operate, and these assumptions were then fed into the requirements developed and the system-design derived. This was evidenced during the \textbf{analysis} and \textbf{design} phases where participants were required "to assume [the user has] some training on how to use such a tool" and "that operators will follow what they need to follow to perform the task".

Feedback was discussed as being gathered from users during design workshops for new products, through reporting mechanisms for existing products, and during user testing. One participant said that at the \textbf{analysis} stage of a project, "[they're] able to observe [operators] doing things the old way, [they're] able to discuss with them opportunities for doing it in different ways". During \textbf{design} and \textbf{implementation}, they can work with the operators to understand "What is easy what is hard and then get immediate feedback from them as [they] draw up new ideas, build proof of concepts and minimal products and things". Similarly, the clients of another participant "come in to test the system through the development and at the end". Employment of \emph{feedback} at the \textbf{testing} stage of development is a common technique to ensure that a product is suitable for the intended clients; in one example of this
"[the clients] were given the training and then they were let loose and then [the participant] collected the feedback on what was easy or difficult". In a cyclical design approach, in the \textbf{maintenance} phase, "design iterations are triggered by essentially people saying ‘I couldn’t do that. That was hard, that was a problem.’"

Interviewees indicated that designs could be enhanced by the use of a prototype or simulation which, after development was completed, could be modified to reflect the actual system, and then used in system testing. Finally, training of users was often referred to as a mechanism for specifying expected human interaction with a system after it is deployed. 

These methods may impact different development stages but, as with requirements and user stories, they each depend on  communication and cooperation between a range of professionals and users. Assumptions come from both the designers and the developers; prototyping of the system needs designers, developers, and human factors specialists; user feedback requires both users and those actioning the feedback; and training is dependent upon developers and designers to deliver and users to receive.

Whilst there were many methods and processes discussed by participants, one of the labels we have defined is \emph{None} as several participants indicated no particular method, process, or notation being used during their design process. Five out of the 14 participants indicated having no predefined processes, two explicitly stating this, despite all five then referring to methods they used, such as, \emph{Requirements}, \emph{User Feedback}, \emph{User Stories or Scenarios} and \emph{Flow Diagrams}, among others. 

\subsection{Tools}\label{subsubsec:analysis_tools}
The tools referenced during the interviews, found in Table~\ref{tab:tools}, were categorised into 19 labels and 5 codes. Some of the tools overlapped multiple labels, such as an internal flow diagram tool, which falls within both the \emph{Internal Tool} and the \emph{Flow Charts \& Diagrams Tool} labels.  

These tools were all discussed in relation to particular methods and the methods in question can be found in the second column of Table~\ref{tab:tools}, namely ``Method/Process Name". Most participants discussed tools and methods in tandem, however some were prompted to share the tools they used to achieve their design method.

The majority of the categories, 16 out of 19, were related to digital tools. Of the 14 available for analysis (those other than internal tools and proprietary software):
\begin{itemize}
    \item 13 offer ways for users to \textbf{collaborate} within them, such as Google Docs\footnote{Google Docs: https://www.google.co.uk/docs/about/} and Figma\footnote{ Figma: https://www.figma.com/}; 
    \item 12 are available \textbf{across multiple platforms}:~Doors\footnote{Doors:  https://www.ibm. com/products/requirements-management} and Adobe XD\footnote{Adobe XD:  https://adobexdplatform.com/} included; 
    \item 10 allow users to interact or work with \textbf{graphical representations}:~CAD\footnote{CAD: https://www.autodesk.com/uk/solutions/cad-software} and Mermaid\footnote{Mermaid:  https://mermaid.js.org/}, for instance; and
    \item nine have \textbf{textual components}, like Enterprise Architect\footnote{Enterprise Architect: https://sparxsystems.com/products/ ea/index.html} and Microsoft Suite\footnote{Microsoft:  https://www.microsoft.com/ en-gb/microsoft-365/products-apps-services}.
\end{itemize}

All of the tools, barring the Cognitive Work Analysis Tool, include a capacity for facilitating \textbf{Collaboration}. This feature is a primary functionality for one participant who states that "[they] personally like to use a tool called Miro and capture the work because [they] can quickly share it and get others to critique it and collaborate on it". This critique and collaboration may be internal to the design team or external, including customers, as with another participant whose tool selection is determined by the customers they collaborate with: "we might if we’re collaborating with some customers, use some of their JIRA or Atlassian tools, for some of the user stories, that sort of thing".

Collaboration is more achievable in \textbf{cross-platform} tools that enable all necessary stakeholders access regardless of their device type. Examples include web-based tools, such as those that enable the use of "online white boards to capture the user journeys and allow [participants] to collaborate across those different tasks that need to be carried out". \textbf{Cross-platform} tools also aid individuals in the design process via increased ease-of-use, as with a participant who has "been using more like OneNote just because I've got everything accessible in one place".

Both \textbf{graphical} and \textbf{textual} tools are utilised by the interview participants, with one explicitly stating that they "like to look at the early data capture using tools like Miro. Because it's very visual". Tools with \textbf{textual} components were referred to multiple times as being employed for \emph{requirements} specifications, with one participant writing "fairly high level documents just using word or office applications", and another compiling and extending user requirements through tools "as simple as, like, Excel". Six of the tools referenced offer both \textbf{graphical} and \textbf{textual} interfaces, with one participant sharing that "[they] use tools like Figma and Google Docs to draw out stuff" despite Google Docs being primarily a word processor \cite{googledocs}. 

Tools coded as \textbf{Natural Language} are those that enable verbal or written communication without any defined structure. Such a lack of structure is useful when participants need "to interact with experts, the domain, and [the experts] do not manage any formality. So [the participants] need to keep simple and write natural language". \emph{Verbal communication} employs natural language in conversations that are "discussive and anecdotal rather than numerical and analytic". 

\emph{Whiteboard or Post Its} were referenced by eight out of the 14 participants, making this the most frequently used tool and the only tool that the majority of participants utilise. \emph{Whiteboards and Post It} notes are available to use as both physical and virtual tools, which increases their \textbf{cross-platform} accessibility. They are versatile tools and as such can be used in a variety of manners including but not limited to:~writing user stories, drawing out user or control flows, sketching UX mock ups or envisioning proposed requirements. They are tools that can be used by individuals for planning or practising the work at any stage of the development life cycle. Their ability to focus shared attention and facilitate turn-taking makes them  well suited for use in workshops and team meetings, both for \textbf{collaborating}  on and collating ideas \cite{ball2021}.

\subsection{Standards}
\label{subsubsec:analysis_standards}

Ten of the 14 participants were asked to name the standards that they followed during their design process. Those not asked were system users, or had interviews in which time was constrained and as such other questions that give a more direct understanding of their work were prioritised. The labels for the standards are in Table~\ref{tab:standards}. 

The majority of those asked referenced the use of ISO standards as the mechanism to ensure a high quality of design. Four standards in particular were referenced directly: ISO 62366-1 \cite{iso62366}, ISO 20251 \cite{iso20251}, ISO 9241 \cite{iso9241} and ISO 3407 \cite{iso3407}. 

The NATO Architecture Framework v4 \cite{nato} is of particular interest due to it requiring a sequence diagram of the system under design, named the ``Logical Sequence diagram". Professionals working on a system that must comply with this framework have familiarity with UML sequence diagrams.

\subsection{Human Behaviours Considered}\label{subsubsec:analysis_behaviours}

Analysis of participants interview transcripts has identified 21 different ways in which humans are considered during design. The labels for these consideration points can be found in Table~\ref{tab:behaviours}. Some of these ``behaviours" were explicitly stated by the participant when asked how and when they took human behaviour into consideration during their design of new products. Others were taken from discussions about the human-related projects and products the participant was a part of designing. 

These``behaviours" have been categorised and coded into \textbf{Individual State}, \textbf{Individual Trait} and \textbf{Environmental}. \textbf{Individual State} refers to the current mood of the individual person, something which may change in a short span of time. \textbf{Individual Trait} refers to a characteristic or attribute that an individual may have, something that is innate or can change over a long period of time. \textbf{Environmental} refers to something external that affects large groups of people physically or mentally. 

Of the behaviours mentioned as considered by the participants, the majority were \textbf{environmental}, with \emph{Culture} being the most commonly mentioned as more than two thirds of participants considering this within their design process. \emph{Culture} is a broad term and is used here to refer to the behaviour of a collective as the result of values, beliefs, and perceptions. An example of this is safety culture in which individuals act according to these beliefs as opposed to the safety instructions provided. One participant shared that they "have a very strong industrial focus, a very strong culture of safety in the business". Whilst this can lead to a stronger understanding and application of correct safety procedures, it can also contribute to injuries and incidents if a poor safety culture exists \footnote{Health and Safety Laboratory UK: https://www.hsl.gov.uk/what-we-do/safety-culture}. Another case for cultural consideration may be where culture influences expected system operation, as in some cases "there’s a social contract in terms of how you expect [a system] to react and that’s come from culture, history". Additionally, human-robot interaction is influenced by the "bit of culture and age in how you take technology and what you do with it".

\emph{Usability} (UX principles of design), \emph{Safety} (freedom from unacceptable system risk), and \emph{Ergonomics} (physiological principles of design), were mentioned by over half of the participants. In one example presented by a participant, multiple of these factors were examined during user testing where users were questioned on "what was easy, what was difficult, either ergonomically or from the UI point of view". Each of these \textbf{environmental} influences have associated international standards dictating how the human should be considered~\cite{iso9241, iso45001, iso6385}. Consideration of these aspects of human behaviour may stem from these standards, widely available training and courses, vast quantities of research into their necessity, and job roles dedicated to their consideration, such as, UX designers, safety engineers, and human-factors engineers. Collaboration between such experts could include "work[ing] with your safety engineer to agree [on] the human factors requirements and the safety requirements" for a system.

Designing in accordance with what is generally done or expected, that is, \emph{Convention}, was referred to at an equal rate as \emph{Usability}, \emph{Safety} and \emph{Ergonomics}. One participant described convention as meaning "that you want to be familiar" with the system you are interacting with. This convention could be based on regulations or influenced by culture, as discussed previously, including historical expectations from existing systems and societal expectations. Regulations can be in the form of standards denoting the UX or safety requirements. Preexisting expectations influence design, as with one participant whose "robot is car shaped so a lot of how [users] physically interact is already governed by how [users] already know how to get into a car and drive it". Further, when interacting with a social robot, humans may expect human-like abilities conforming with societal expectations.

Participants noted that there are both benefits and negatives to following convention during design. When updating existing systems, maintaining convention reduces the requirements for additional training, especially when "our operators are still the previous operators, so they’re trained on the old systems". However, when introducing new machine-based systems, getting "people to behave naturally is really interesting and that's a problem". Designing a new system based upon the ``successful" operation of a similar, or predecessor, system often results in savings in the investment of resources. Conforming to regulations ensures a safer system and should increase system usability. However, should convention be the sole driver of a design, human behaviour would not be considered and potential user pain points in existing systems would be ignored.

The sole \textbf{individual} ``behaviour" considered by the majority of participants was the \emph{Trained User}. The level of training a user may have can change over time and as such this was classified as an \textbf{individual trait}. Considering users as trained allows for designers to assume a level of competence and understanding of the system and how to interact with it. From this, designs can be created with a defined expected user behaviour comprising "all the procedures that a human should be trained and expected to follow". Verification and validation tests, to determine system functionality and correctness, can be run with this expected behaviour in mind.

Other ``behaviours" of note, each of which mentioned by five of the fourteen participants, were:~\emph{Unpredictable} and \emph{Task-Oriented}. The unpredictability of human beings, their nondeterministic nature, was indicated to be of vital importance for consideration when designing safety-critical systems. The design and verification of systems with human-robot interaction is a challenge given that "[y]ou can say that your robots will do this and this, but human beings can do anything". Recognising that humans are likely to attempt "testing [system] boundaries is a really big thing regardless of the system. We are all guilty of going ‘oh, I wonder if it’ll work here’". One participant indicated that they overcome this unpredictability by designing systems to be simple and constrained, "generally assuming that operators will follow what they need to follow to perform the task and by design not letting them do any other things" that would deviate from the task-oriented path of interaction that leads to their goal.

When it comes to design, one participant stated that ``it starts with the design. And you need to understand the capability of the human in terms of what humans are really good at, and in terms of what humans are not so good at. And the capability of the system. And always be aware that the system is being designed by a human." This was corroborated by another participant who indicated that ``the difficulty is the mindset of the person that's creating the model." It was mentioned that, after all, humans are impossible to predict and modelling them, or otherwise considering their potential interactions, accurately and completely, during a system design is difficult.

\subsection{Use of Sequence or Activity Diagrams} 
\label{subsubsec:analysis_seq}

Five of the fourteen participants indicated use of sequence diagrams and seven expressed their use of activity diagrams. Those that spoke of using activity diagrams also used the term to describe flow charts. 
Twelve out of fourteen participants had used at least one of either of the two diagram types. 

With regards to sequence diagrams, one participant said the following about users understanding of sequence diagrams: ``if they're an automotive company then they tend to understand them because I think they use them within their own development process. But if I look at maritime for example, and certainly rail, I don’t think they'd really understand. Not in a sort of general sense anyway. There might be individuals that have that knowledge. I find it varies; it tends to vary across organisation and sector." 
On the other hand, another participant, when referencing end users within the rail industry, contradicted the prior statement by sharing that they have ``shown a lot [of sequence diagrams] to end users recently, in the project, to build up their knowledge about what the system does and where the system talks to each other. Then when it interacts with a person and where the person needs to do a thing. And they've generally been able to consume them." 

The opposition in statements from the two participants, with regards to the understanding of sequence diagrams by those in the rail industry, implies an individual's ability to understand these diagrams is independent of their job role and sector. 

A field in which sequence diagrams are used frequently is software engineering \cite{lu2014}, and one participant said they had ``seen many cases where [a software] engineer has come up to [them] and gone `oh well I've done a sequence diagram' and [they] look at it and go `oh well that's great but you've modelled the system and you've forgotten the user'". This reinforces the need for professionals at various stages of the development cycle, such as software engineers and human factors engineers, to be involved with the generation of the sequence diagrams modelling the system. 

\subsection{Experience with UML} 
\label{subsubsec:analysis_uml}

Despite the literature indicating UML as the most commonly used modelling language, only two of the participants use UML regularly. Two said that UML was used within their company but they did not use it personally, and a further two have experience with UML but do not use it in their current role.

The remaining eight of the 14 participants stated that they have no experience with UML. This is of interest given 13 of the 14 participants use, or have experience with, sequence or activity diagrams. So, they are, in fact, without knowing, using part of the UML notation or at least a notation akin to UML sequence diagrams.

\section{Discussion}
\label{sec:discussion}

From the content analysis of the interviews undertaken, answers to our open questions and a number of requirements for the notation can be derived, as discussed in Sections~\ref{subsubsec:interview_open_question_analysis} and \ref{subsubsec:interview_reqs}, respectively. We have also identified a theme through thematic analysis of the participants transcripts, presented in Section~\ref{subsubsec:interview_comms}.

\subsection{Analysis against open questions}
\label{subsubsec:interview_open_question_analysis}

Following the content analysis, the questions in Section~\ref{subsec:summary} can now be answered. Below we summarise those answers. Appendix~\ref{app:int_data} gives a complete account of the result of the content analysis, listing behaviours, tools, standards, and processes discussed. 

\begin{itemize}
    \item What human behaviours are generally considered during robotic system design? 
\end{itemize}

\emph{There have been 21 human ``behaviours" identified as thought about when creating the design. These ``behaviours" encompass anything that impacts the way a human interacts with a system, such as fatigue, distraction and level of training. The most commonly considered are culture, usability, safety and ergonomics. The "behaviours" include those attributed to the \textbf{individual} and those influenced by the \textbf{environment}.}

\begin{itemize}
    \item What tools are used to capture human behaviour in design? 
\end{itemize}

\emph{Analysis has identified 19 different tools as being used to facilitate the 26 different methods of thinking about ways in which a human interacts with a robotic system. These tools include internal and proprietary software, alongside pen and paper, whiteboards, questionnaires, Doors, Google Docs, and Microsoft Suite.}

\begin{itemize}
    \item Are standards followed during design with regards to human behaviour? 
\end{itemize}

\emph{Participants have spoken of 14 industry standards followed during their design process to ensure a high-quality design, including internal guidelines, ISO standards, and NATO guidelines.}

\begin{itemize}
    \item Is UML used in robotic-system design?
\end{itemize}

\emph{UML is currently being actively used by two of the 14 interviewed participants with a further two being aware of its use within their company. This being said, 12 of the 14 participants have shared how they use sequence or activity diagrams and, as a result, use UML during their design process.}
\\
\\
\noindent The numbers of tools and methods indicate a lack of consistency in HRI design approaches, not only across companies, but even within a single company. So, rather than defining requirements to align a notation with a universally-used method or tool, any requirements derived from the interview analysis should focus on the codes. The requirements should consider the entire software-development lifecycle, with a focus on \textbf{analysis} and \textbf{design}, along with the features of referenced tools, such as being \textbf{graphical} or \textbf{collaborative}. These requirements are found within Table~\ref{tab:reqs} and are discussed in Section~\ref{subsubsec:interview_reqs}.

\subsection{Communication}\label{subsubsec:interview_comms}

Besides answering our open questions, the interviews have highlighted a challenge in the design of robotic systems:~communication between those operating at different stages of the robotic development life cycle. The methods and tools identified as being used during design have been selected to address this issue and as such communication comprises the theme identified during our thematic analysis. 

As a notation requires the integration of human-robot interaction, control-software, and robotic-platform models to support verification of the whole system, we rely on communication between those designing the human-interaction support, and those designing the software and hardware of the system. It is unrealistic to expect those designing the software, those designing the hardware, and those designing the human-robot interaction to have the same knowledge and skills. Providing a framework within which these designers can communicate the parts of the system that they have designed, in a way that the other designers can understand, is crucial. 

As already said, when talking about working with an external design team, one participant noted that ``there's a really interesting thing with user persona in traditional UX workshops, usually those are humans, but actually our vehicles, our robots, are essentially another persona." Considering the robotic system as another persona entails having knowledge of its behaviour and capabilities. This reinforces the view that software and hardware engineers are required to work alongside UX designers and human-factors engineers, among others, during UX workshops.

User-centred design is dependent upon the communication between the system designers and the prospective users of that system. This communication has been frequently highlighted by participants through their discussion of the design methods used, namely:~\emph{Shadowing or Observing}, \emph{Training}, \emph{User Feedback}, and \emph{User Interview or Consult}. Another design method in which communication with users may be required is a design \emph{Workshop}. One participant discussed how they ``brought in a user-centred design company that ran a lot of workshops with human-factors people, system-engineering people, and users like air-traffic controllers to try and decide what the system would need to look like to be able to design it". A mechanism for documenting system flow, including how a user should interact with the system, is necessary to facilitate conversation with users during both design and training.

The proposed intuitive nature of the notation, as indicated in \emph{requirement 3} of Table~\ref{tab:reqs}, would allow for anyone at any stage of the development life cycle, including prospective users, to understand the models described using that notation, thereby providing a platform for constructive communication during design. The addition of \emph{requirement 9}, in Table~\ref{tab:reqs}, for the integration of the notation within a collaborative tool is another method to facilitate and promote communication.

\subsubsection{Standard-Driven Design}\label{subsubsec:interview_standard-driven}
Analysis of the interviews identified the use of phrases such as "requirement", "regulation", "guideline", and "contract" to reference a standardised design approach. Twelve of the participants used these phrases during their interview, referencing some aspect of standardisation in their choice of methods, tools, and the human behaviours they considered during design.

Standards and best practices, as discussed within the interview and used in industry\cite{iso15066,lawrence2025,bs86112, caavlos}, are applicable at the international, governmental, sector, company, project and societal level.

The International Organization of Standardization, ISO \cite{iso}, was referenced by five participants as defining the standards that they rely upon. A participant within the nuclear sector stated that their company "have developed guidelines for user facing parts of our systems and that benefits from ISO standards or existing industry standards in general". Industries such as aerospace, pharmaceuticals, manufacturing and medicine have high quality standards and regulations by which systems must strictly adhere with one participant stating that
"in those industries the requirements are pretty hard and fast". This implies that standards in other industries are more flexible, as demonstrated by a participant who said that they do not generally "consider the standard, [they] just use [their] experience and the customer's experience and wishes to guide what [they] make."

To design systems that comply with regulations, "you try to get your requirements to meet the standards or you have elements from the standards encased in your requirements". These requirements refine, at a project level, the standards that the system is expected to comply with. Subsequent definitions of "a test and then a traceability matrix between the requirement and the output" are used to ensure compliance with the standard. To achieve this, designers may need to consult "what the rule book says we’re supposed to be doing" when it comes to methodology and tool choices.

In addition to design approaches, participants also spoke of the "expectation" on them to provide products with "compatible" functionality to "existing" systems.  Certain sectors such as "the railway" are "traditional organisation[s]" and present a challenge if trying to introduce new system functionality, compounded by the fact that "passengers are quite traditional in their expectations as well." Convention was previously discussed in the content analysis and places expectation on system operation: "there might be a reason, there might be a hardware reason, or a safety reason or rationale, but most of the time, no, there's just kind of like a legacy or heritage rationale". This adherence to convention can both increase initial industrial uptake of a system and restrict potential innovation. Similarly, adherence to regulations and standards can result in both the promotion and restriction of technological advances \cite{knut2017}. One participant shared that they face restrictions through contractual obligations as "[they're] constantly trying new things but [they're] very limited to what's in the contract. Pre-contract research-y stuff [they're] much more flexible".

Compatibility with existing standards would mean designers prescribing to the standard already have the knowledge of how to use the notation, thereby increasing the industrial adoption rate of the notation through lesser need of user training \cite{tornatzky1982}. Utilising a UML sequence-diagram foundation for the notation, as specified in \emph{Requirement 5}, complements the standards defined by both the NATO Architectural Framework~\cite{nato} and the International Atomic Energy Agency~\cite{international2010iaea} who recommend the use of sequence diagrams for the representation of interactions. 
Additionally, specification of capabilities, as proposed in \emph{Requirement 11} of the notation, can be used to clarify connections between system models and the requirements of the system, providing evidence of their inclusion in the design.

\subsubsection{Subjective Design}\label{subsubsec:interview_additional_theme}
The third theme identified throughout the interview study was the use of subjective design choices. Subjectivity pertains to the unique perspective of an individual as shaped by their beliefs, perceptions, emotions and past experiences \cite{mw:subjectivity}.  This presented itself through interpretation of abstract design specifications, making assumptions about user interaction, designing based on personal experiences, and the inherent subjectivity within natural language communications \cite{wei2008}. This theme compliments the standard-driven design theme, as the interpretation of standards can be subjective, and provokes challenges which can also be encompassed by the communication theme.

\emph{Requirement specifications}, referenced in the previous section for their use in standard-driven design, are primarily specified in natural language \cite{mich2004}. The intrinsic ambiguity of natural language opens these specifications to subjective interpretation and definition \cite{umber2011}. In some cases, the specification of requirements may necessitate the understanding of another persons intentions. This was demonstrated by one participant who converses with users and then "convert[s] those conversations and interviews, focus groups, into user requirements for the system". The specified requirements are defined through the participant's subjective belief of "What would a user expect" from the system.

One participant expressed the challenge that abstract requirement definition can cause, as they "didn’t have design engineers so software engineers were just doing what the requirement is. So if you give requirements to a software engineer, they will develop it as best as they understand, or as best as they would like to design it, and then they would give it to the operators and the operators would make a huge fuss". In this instance, the software engineer did not interpret the requirements in terms of the user experience and, as such, whilst the requirement was technically satisfied, the product was not suitable for purpose. Similarly, a lack of requirements for user experience necessitates "the programmers to engage their intuition as to what they think a reasonable interface would be like". Communication, as identified in the initial theme, plays a role in clarifying the understanding of a requirement outside of ones personal interpretation.

Personal experience, and assumptions, are referenced by 10 of the participants as justification for design decisions. One participant stated, "you have to assume some training on how to use such a tool" as this aids in the design process, by allowing designers to focus on expected interaction and operation of the system. The expectation that users would have some level of training when interacting with a system was a frequently mentioned assumption of user interaction. Another such assumption is that humans will function in a task-oriented manner, 
"generally assuming that operators will follow what they need to follow to perform the task and by design not letting them do any other things".

Experience is a useful tool for aiding in design, as with one participant whose design "was reflecting human experience, in terms of [their] colleague who was ex RAF, about how you should behave in that situation and encoding that. So it’s capturing that human knowledge, and basing it on things like rules of the air and then extending it with what the human experience can tell you, which goes beyond rules of the air".  In addition to providing insights into user requirements and expectations, experience can also aid when designing similar products: "I will always think back to the experiences that I've had and the sort of issues. We learn a lot more from our mistakes than we do from our successes".

Subjectivity presents additional challenges during design when considering user perception of a system. For example, "users often perceive aesthetically pleasing design as design that's more usable", so whilst a system may be operationally functional, if the UX is not pleasing then it may cause users to voice issues. A similar concept applies in safety where, for users, the safety of a system is "not the technical or functional safety of it, if you like, but actually the human perception of ‘what is safe to me as a human occupant’".


As subjectivity is inherent in the interpretation of any design, conforming to the standard for UML sequence diagrams~\cite{Cook2017}, as defined within \emph{Requirement 5}, assists in the reduction of ambiguity and consequently opportunities for interpretation. Additionally, facilitation of effective communication, through use of the notation, would enable a shared understanding of the system across the development lifecycle. The concretisation of requirements through presentation via the definition of capabilities within the notation, \emph{requirement 11}, aids in the communal interpretation of abstract specifications.

\subsection{Expert-Derived Requirements}
\label{subsubsec:interview_reqs}

The UNA performed on the expert interviews has resulted in the identification of the requirements detailed within Table~\ref{tab:reqs}. The requirements specifically derived from the interviews are those numbered:~\emph{3, 4, 5, 9, 10, 11, 13, 14}, and \emph{15}. Requirements \emph{6, 7, 8} and \emph{16} are further supported by analysis of the interviews. We recall that the other requirements have been derived from our study of the literature. 

Designing a notation for use by the defence sector might include aligning with the NATO Architecture Framework sequence-diagram notation~\cite{nato}. This requires the specification of actors as services, nodes, and resources across various diagrams, as well as the labelling of messages as data elements. Adding these required identifiers may leave the notation cluttered for general use when such concepts are not needed or meaningful.  \emph{Requirement 3} has been defined to ensure the notation is capable of modelling a wide array of applications, like the 47 various examples discussed by participants during the interviews. This does not prevent the use of special forms of actors and messages to satisfy the NATO Architecture Framework. 

The human behaviours mentioned throughout the interviews all result in an impact on human interaction with a system, both in the time taken and the accuracy of the interaction. So, representation of time properties~(\emph{requirements 6 and 7}) and allowing for the modelling of potentially alternate uses of a system~(\emph{requirement 9}) is important to support reasoning about properties dependent upon human behaviour. 

Interviewees have discussed considering varying opposing individual states and traits during design, such as trained and untrained users, or focused and distracted users. Being focused or distracted is a behavioural state that can change quickly and as such can be modelled through conditions in a sequence diagram. The level of training a user has does not change significantly within a use-case scenario and as such modelling a trained user and an untrained user in the same sequence diagram can result in unnecessary complexity. Being able to create multiple sequence diagrams for a single scenario~(\emph{requirement 10}) allows designers to model system flow for a wider variety of human behaviours. 

To enable all professionals involved in robotic design to use the notation, regardless of their role, it needs to be intuitive~(\emph{requirement 4}). \emph{Requirement 5} extends this by ensuring those with prior knowledge of sequence diagrams can understand the notation as there are no changes to existing UML sequence diagram constructs, only additions. This also reduces the opportunity for ambiguity in design by complementing the standardisation of UML sequence diagrams.

As designing systems with human interaction requires that designers "understand the capability of the human" and the "capability of the system", "what are the capabilities it will provide, how will you provide it, how will it be used [...] who are your users, what are their allocated capabilities and functions", the notation should provide a concrete method for the definition of these capabilities, \emph{requirement 11}. This supports and encourages communication among experts on human behaviour, software and hardware during the design process. This communication is further supported by the distinction of scenario actors, \emph{requirement 8}, corresponding to these experts: human, software and hardware.

\emph{Requirement 13} encourages and enables usage of the notation by industry and academic professionals, particularly with regards to verification of capabilities. Whilst some interview participants spoke of using whiteboards for sequence diagrams, the majority spoke of using digital tools. Integrating within a digital tool also facilitates the possibility of automatically transforming the sequence diagrams into a notation with support for verification. As only one participant referenced modelling systems through proceduralisation, automatic transformation makes the notation more appealing by avoiding the need for users to learn this technique.

Perhaps surprisingly, no preference between graphical and textual interfaces has been identified, as such, \emph{requirement 14} indicates a graphical interface as a potential extension of the notation development. Appealing to potential users by adding a collaborative element, as seen in many of the tools referenced by participants, is another possible development extension indicated in \emph{requirement 15}.

Examples of sequence and activity diagrams were shown to 7 interview participants due to their being unfamiliar with the names provided, with all 7 then indicating their familiarity with such diagrams. Examples are a useful resource for understanding, both during design and training, and \emph{requirement 16} is an extension to offer this assistance.

\section{Requirements Evaluation} \label{sec:req_eval}
The UML sequence diagram notation \cite{Cook2017} has been evaluated against the sixteen requirements defined to validate that these diagrams do not already satisfy the requirements specified.

Various avenues of work, investigated in this article, provide mechanisms for the automatic translation of sequence diagrams into formal notations, satisfying \emph{requirement 2}. UML sequence diagrams are not designed for a specific use case, instead, they are capable of modelling any scenario of interest (\emph{requirement 3}). The intuitiveness of sequence diagrams is not explicitly measured, however, and from the interview study it is implied by the end users who have "generally been able to consume [the diagrams]" and therefore potentially satisfying \emph{requirement 4}. \emph{Requirement 5} is satisfied by design. The $TimeConstraint$, $TimeExpression$, $TimeObservation$, $DurationObservation$, $Duration$, and $DurationConstraint$ constructs enable the modelling of, and reasoning about, both nondeterministic and deterministic time properties (\emph{requirements 6 and 7}). Similarly, the $Alt$, $Opt$ and $Loop$ constructs enable modelling of conditionalities (\emph{requirement 9}). Satisfying \emph{requirement 13}, there are numerous tools which support the development of sequence diagrams \cite{enterprisearchitect,Mermaid,msvisio,osorg} through the use of a graphical interface (\emph{requirement 14}).  Collaborative capabilities are offered by some of the tools~\cite{enterprisearchitect,Mermaid,msvisio} for creating sequence diagrams, \emph{requirement 15}, and all provide examples of sequence diagrams within their documentation (\emph{requirement 16}).

Whilst many sequence diagrams can be created for use cases, there are no defined methods of grouping these within a single model (\emph{requirement 10}). Capabilities are implied within sequence diagrams through the interactions initiated and received by lifelines; there is no mechanism to specify these otherwise as stated in \emph{requirement 11}. The integration of sequence diagrams with control design models, \emph{requirement 12}, depends on the mathematical notation it is transformed into and the notation of the control model. For example, the rules of Jacobs and Simpson \cite{jacobs2015} transform sequence diagrams into CSP which could be connected to the CSP generated by RoboChart \cite{miyazawa2019}, a language to define platform-independent models of robotic control software.

Sequence diagrams are not concise and tractable, \emph{requirement 1}, as they have various constructs whose definition is abstract, or for which the literature does not reach a consensus on definition, such as the strict construct~\cite{iso19505,chen2020,Shen2011,ejnioui2013,mathworks,ionos,muram2016}. They are also not designed to explicitly distinguish between actor types, as necessitated by \emph{requirement 8}, though some tools enable the use of symbols for lifeline types, such as user or database. 

Of the requirements defined, UML sequence diagrams satisfy 11 and could, under certain circumstances, satisfy a further 3. However, the satisfaction of these requirements holds only when each requirement is considered separately. Of the approaches and tools analysed, there are none which satisfy more than 10 of the requirements as is achieved through use of collaborative tools for sequence diagram creation, including Mermaid \footnote{ https://mermaid.js.org/,} Enterprise Architect \footnote{https://sparxsystems.com/products/ ea/index.html} and MS Visio \footnote{https://products.office.com/en/ visio/flowchart-software}. 

As such, a new notation is necessitated by the requirements defined.

\section{Conclusion}\label{sec:conclusions}

Undertaking a UNA of interviews with industry professionals working with HITL robotic-system design has emphasised that the methods of design and verification for robotic systems are as varied and diverse as the applications they are used upon. That variation is evident in the fact that 14 interviews led to the identification of 19 tools used to apply 26 processes, methods and notations during HRI design; the 14 industry standards noted as being adhered to through the design process; and, the 21 different ways to consider a human interacting with the system. 

The theme of communication identified has enforced the necessity for a notation to enable design and verification approach that is understandable and usable by various stakeholders involved in the development of a robotic system, from human factors and psychologists through to software engineers and roboticists. 

As a result of the UNA and literature review analysis, we have derived 16 requirements for a notation and, in turn, for the creation of a generalised design approach for human-robot interactive systems. The requirements derived are listed, with their associated motivations, in Table~\ref{tab:reqs}.

Through the application of these requirements, we can define a generic, notation-based, approach for the design and verification of robotic systems with humans in the loop. Using UML as a foundation for the notation increases the ease of use and understanding of the approach. Together, the requirements and UML-basis can facilitate constructive communication between those involved in all stages of the robotic development life cycle and provide confidence in the correctness of the resultant design.

Analysis of the requirements and whether they are satisfied by existing notations for modelling human-robot interaction, other than sequence diagrams, is one of the next steps in our work. Further avenues include verification of the requirements, through deductive qualitative analysis~\cite{fife2024}, and extension of the interview study to include participants from further geographical locations and industrial sectors.


\begin{table}[ht]
\rowcolors{2}{white}{lightgray!80!white!30}
\begin{tabular}{l | p{0.45\linewidth} | p{0.45\linewidth}}
\hline
 & \textbf{Requirement} & \textbf{Motivation} \\
\hline
1 & The notation \textbf{MUST} be concise and tractable & To allow for the conversion to a mathematical notation\\
2 & The notation \textbf{MUST} be able to be automatically translated into a formal notation for reasoning & To increase usability by removing a need for specialised modelling knowledge, whilst still enabling formal verification \\
3 & The notation \textbf{SHOULD NOT} be specifically designed for a given use case or sector & To accommodate a broad range of applications \\
4 & The notation \textbf{SHOULD} be intuitive & To ensure usability and so that expert training is not needed for various stakeholders in the robot development lifecycle to partake in and understand the model development\\
5 & The notation \textbf{SHOULD NOT} change constructs already present in UML sequence diagrams & To ensure usability by those familiar with UML sequence diagrams \\
6 & The notation \textbf{MUST} be capable of representing time properties and supporting reasoning about such properties & To represent the effect of human behaviour on HRI, and to cater for  modelling and verification of the vast majority of robotics applications, which are time sensitive  \\
7 & The notation \textbf{MUST} be capable of representing nondeterministic time properties and supporting reasoning about such properties & To represent the unpredictability of human behaviour \\
8 & The notation \textbf{MUST} be capable of differentiating human and software/hardware actors & To allow for the connection of mathematical models representing the software/hardware to allow for compositional validation and verification \\
9 & The notation \textbf{MUST} have constructs for conditionalities & To facilitate representation of different user flows and behavioural states alongside levels of accuracy in HRI \\ 
10 & The notation \textbf{SHOULD} be able to accommodate multiple diagrams for a single use case & To facilitate the representation of different human “behaviour” traits in separate diagrams such as level of training \\
11 & The notation \textbf{MUST} have a method for defining capabilities & To facilitate the connection of software models and the notation, alongside potentially assisting in the automation of the conversion to a mathematical notation \\
12 & The notation \textbf{SHOULD} support the definition of models that can be integrated with control design models & To facilitate creation of a system-level model view through connecting with, for example, associated software models \\
13 & The notation \textbf{MUST} be integrated within a tool & To facilitate wider use of the notation by various stakeholders \\
14 & The notation \textbf{COULD} have a graphical interface & To make the notation more appealing for industry application as tools used in industry for design frequently have a  graphical interface \\
15 & The notation \textbf{COULD} be integrated within a tool offering collaborative capabilities & To make the notation more appealing for industry application as tools used in industry for design frequently have collaborative capabilities\\
16 & The notation \textbf{COULD} be accompanied by examples of usage & To assist in the usability of the notation  \\  \hline
\end{tabular}
\caption{HRI notation requirements with their motivation and associated research objectives}\label{tab:reqs}
\end{table}

\begin{appendices}

\section{Content Analysis}\label{app:int_data}
In this appendix we present the data obtained from the content analysis.

Tables~\ref{tab:methods1} and \ref{tab:methods2} depict the processes, methods, and notations referenced as used in the design of robotics. Each process has the corresponding stages of the development lifecycle indicated. Table~\ref{tab:tools} lists all tools spoken of during the interviews, with each analysed for their collaborative  and cross-platform capabilities, and their graphical, textual or natural language input form. Table~\ref{tab:standards} lists the standards and their purposes identified through the interviews. Finally, Table~\ref{tab:behaviours} contains all of the discussed ways in which humans are thought of during design. Each of these ``behaviours" is classified as \emph{Individual State}, \emph{Individual Trait} or \emph{Environmental} depending on how it may change over time and the breadth of its impact.

\begin{sidewaystable}[ht]
\resizebox{0.97\linewidth}{!}{
\rowcolors{2}{white}{lightgray!80!white!30}
\begin{tabular}{ p{0.15\linewidth}  p{0.33\linewidth}  l  l  l  l  l  l  l }
\hline
&&\multicolumn{7}{c}{\textbf{Codes}}\\ \cmidrule(lr){3-9}
\textbf{Method/Process Name}&\textbf{Explanation}& \rot{75}{\textbf{Planning}} & \rot{75}{\textbf{Analysis}} & \rot{75}{\textbf{Design}} & \rot{75}{\textbf{Implementation}} & \rot{75}{\textbf{Testing}} & \rot{75}{\textbf{Deployment}} & \rot{75}{\textbf{Maintenance}}\\
\hline
Activity Diagrams& A graphical representation of the task flow&&$\checkmark$ &$\checkmark$ &$\checkmark$&&$\checkmark$&\\

Agile & A development approach in which the lifecycle stages are applied in short “sprints” &$\checkmark$ &$\checkmark$ &$\checkmark$ &$\checkmark$ &$\checkmark$ &$\checkmark$ &$\checkmark$ \\

Assumptions & Assumptions about the user made by engineers from their own experience or existing knowledge & &$\checkmark$ &$\checkmark$ &&&&\\

Contractual Restrictions & Development for other companies results in contractual agreements about design & $\checkmark$ &$\checkmark$ &$\checkmark$ & $\checkmark$ & $\checkmark$ & $\checkmark$ &\\

Experience & Relying upon the experience of the designers & &$\checkmark$ &$\checkmark$ &&&&\\

External Team & Bringing teams in to handle UX design, user feedback, user interviews etc & &$\checkmark$ &$\checkmark$ &&&&\\

Flow Diagrams & Used to map out the sequential steps of the product usage along with any conditional steps & &$\checkmark$ &$\checkmark$ &&&&\\

HTA & HTAs dictate the individual tasks in the completion of a goal & &$\checkmark$ &$\checkmark$ &&&&\\

Integrated Team & A design engineer working alongside software and hardware engineers &&$\checkmark$ &$\checkmark$ &&&&\\

Internal Team & A seperate design team internal to the company brought in for design tasks &&$\checkmark$ &$\checkmark$ &&&&\\

Manual Testing & Testing of the product or prototype against requirements to validate it &&&&&$\checkmark$ &&\\

Modelling & Modelling of the system in some form. OESD, CSP etc. &&&$\checkmark$ &$\checkmark$ && $\checkmark$ &\\

None & No apparent defined method or procedure &&&&&&& \\

Proceduralization & Modelling the human as a set of procedures, thinking of them as a machine with defined inputs and outputs &&&$\checkmark$ &$\checkmark$ && $\checkmark$ & 
\\
    \hline
       
\end{tabular}
}
\caption{\label{tab:methods1} Codes for Methods, Processes and Notations from qualitative analysis of HRI design approaches}
\end{sidewaystable}

\begin{sidewaystable}[ht]
\resizebox{0.97\linewidth}{!}{
\rowcolors{2}{white}{lightgray!80!white!30}
\begin{tabular}{ p{0.15\linewidth}  p{0.33\linewidth}  l  l  l  l  l  l  l }
\hline
&&\multicolumn{7}{c}{\textbf{Codes}}\\ \cmidrule(lr){3-9}
\textbf{Method/Process Name}&\textbf{Explanation}& \rot{75}{\textbf{Planning}} & \rot{75}{\textbf{Analysis}} & \rot{75}{\textbf{Design}} & \rot{75}{\textbf{Implementation}} & \rot{75}{\textbf{Testing}} & \rot{75}{\textbf{Deployment}} & \rot{75}{\textbf{Maintenance}}\\
\hline

Prototyping or Simulation & Building or creating a visual or physical mock up of a system for initial testing or customer feedback &&& $\checkmark$ &&$\checkmark$ &&   \\

Requirements & Gathering the WOULDs, SHOULDs and COULDs for a system &&$\checkmark$ &$\checkmark$&$\checkmark$&$\checkmark$&&   \\

Risk Assessments & Understanding all possible inputs and outputs along with where these could go wrong &&$\checkmark$ &&&$\checkmark$ &&\\

Sequence Diagrams & A graphical representation of the sequential task flow and actors in a systems use & &$\checkmark$ &$\checkmark$ &$\checkmark$&&$\checkmark$&\\

Shadowing or Observing & Designers shadowing possible users to see their current processes and understand pain points &&$\checkmark$ &&&$\checkmark$ &&\\

SHERPA & A method of error prediction (systematic human error reduction and prediction approach)  & &$\checkmark$ &$\checkmark$ &&&&\\

Traceability Matrix and Tests & A matrix of requirements, associated test cases, outcomes of tests, priority of requirement etc. &&$\checkmark$ &&&$\checkmark$ &&\\

Training & Training future users to understand the expected usage of the product &&&&&& $\checkmark$ &\\

User Feedback & Relying on feedback from existing users of the system to derive requirements that suit the users &&$\checkmark$ &&$\checkmark$&$\checkmark$ && $\checkmark$ \\

User Interview or Consult & Speaking to users during the design stage to gather requirements and get feedback on the design & &$\checkmark$ &$\checkmark$ &&&&\\

User Stories or Scenarios & Dictating expected user behaviour through “stories” of possible actors journeys using the product & &$\checkmark$ &$\checkmark$ &&&&\\

Workshop & Using a workshop environment in which users, human factors and developers work together & &$\checkmark$ &$\checkmark$ &&&&   
\\
    \hline
\end{tabular}
}
\caption{\label{tab:methods2} Codes for Methods, Processes and Notations from qualitative analysis of HRI design approaches}
\end{sidewaystable}


\begin{sidewaystable}[ht]
\resizebox{0.97\linewidth}{!}{
\rowcolors{2}{white}{lightgray!80!white!30}
\begin{tabular}{l p{0.4\linewidth}  l  l  l  l  l }
\hline
&&\multicolumn{5}{c}{\textbf{Codes}}\\ \cmidrule(lr){3-7}
\textbf{Tool Name} & \textbf{Method/Process Name} & \rot{72}{\textbf{Collaborative}} & \rot{72}{\textbf{Graphical}} & \rot{72}{\textbf{Textual}} & \rot{72}{\textbf{Cross-platform}} & \rot{72}{
\textbf{Natural Language}} \\
\hline                       
Adobe XD \footnote{Adobe XD: https://adobexdplatform.com/}& Requirements & $\checkmark$ & $\checkmark$ && $\checkmark$ &\\
AGNA \footnote{AGNA: https://netanalysis.co.uk/download-agna/ }& Requirements && $\checkmark$ &&& \\ 

CAD \footnote{CAD: https://www.autodesk.co.uk/
solutions/cad-software} & Prototyping & $\checkmark$ & $\checkmark$ && $\checkmark$ & \\

Cognitive Work Analysis Tool \cite{cwat} & Requirements && $\checkmark$ &&& \\

Doors \footnote{Doors:  https://www.ibm. com/products/requirements-management} & Requirements & $\checkmark$ && $\checkmark$ & $\checkmark$ & \\

Enterprise Architect \footnote{Enterprise Architect: https://sparxsystems.com/products/ ea/index.html} & HTA & $\checkmark$ & $\checkmark$ & $\checkmark$ && \\

Figma \footnote{Figma:  https://www.figma.com/} & Prototyping & $\checkmark$ & $\checkmark$ && $\checkmark$ & \\

Flow Charts \& Diagrams Tool \footnote{Mermaid: https://mermaid.js.org/, MS Visio: https://products.office.com/en/ visio/flowchart-software}& Flow Diagrams & $\checkmark$ & $\checkmark$ & $\checkmark$ & $\checkmark$ & \\

Google Docs \footnote{Google Docs: https://www.google.co.uk/docs/about/}& Requirements & $\checkmark$ && $\checkmark$ & $\checkmark$ & $\checkmark$ \\

Internal Tool & Flow Diagrams, Training, Requirements & N/A & N/A & N/A & N/A & N/A \\

Jira (Atlassian) \footnote{Jira: https://www.atlassian.com/software/jira} & Requirements & $\checkmark$ && $\checkmark$ & $\checkmark$ & \\

Microsoft Suite \footnote{Microsoft: https://www.microsoft.com/en-gb/microsoft-365/products-apps-services} & Requirements, User Interview, User Feedback, Contractual Constraints & $\checkmark$ & $\checkmark$ & $\checkmark$ & $\checkmark$ & $\checkmark$\\

Miro \footnote{Miro: https://miro.com/} & Requirements, Assumptions & $\checkmark$ & $\checkmark$ && $\checkmark$ & \\

Natural Language/Plain Text & Requirements &&& $\checkmark$ && $\checkmark$ \\

Pen and Paper & Workshop, Requirements, User Stories, User Consult && $\checkmark$ & $\checkmark$ && $\checkmark$ \\

Proprietary Software & Proceduralisation, Requirements & N/A & N/A & N/A & N/A & N/A \\

Questionnaire & User Consult && $\checkmark$ & $\checkmark$ && $\checkmark$ \\

Spreadsheet & User Feedback, Requirements & $\checkmark$ && $\checkmark$ && $\checkmark$ \\

Verbal Communication & User Interview, Workshop, Requirements & $\checkmark$ &&&& $\checkmark$  \\

Whiteboards or Post Its & User Stories, Activity Diagrams, Sequence Diagrams, Flow Diagrams & $\checkmark$ & $\checkmark$ & $\checkmark$ & $\checkmark$ & $\checkmark$    
  \\  \hline
\end{tabular}
}
\caption{\label{tab:tools} Codes for Tools based on qualitative analysis of existing HRI design approaches}
\end{sidewaystable}

\begin{sidewaystable*}[ht]
\resizebox{0.97\linewidth}{!}
{
\rowcolors{2}{white}{lightgray!80!white!30}
\begin{tabular}{p{0.3\linewidth} | p{0.55\linewidth} }
\textbf{Standard Name} & \textbf{Purpose}       \\                                                     
\hline
Accessibility \citep{iso30071, iso17049}       & A variety of standards covering accessibility requirements, eg. ISO 30071-1, ISO 17049                             \\
ASTM Standards \citep{astm}        & Standard procedures governing environmental and engineering services                                               \\
CAA Guidelines \citep{caa}       & UK procedures covering civil aviation                                                                              \\
Coding Guidelines      & Guidelines dictating the actual software development process                                                       \\
DEFSTAN 00-251 \citep{defstan}       & Human Factors Integrations for Defence Systems                                                                     \\
GDPR \citep{gdpr}                  & European data protection regulations                                                                               \\
Health \& Safety \citep{iso45001}       & A variety of standards pertaining to health and safety requirements, eg. ISO 45001                                 \\
Internal Guidelines    & Design guidelines specific to certain companies, organisations or even teams                                       \\
ISO Standards \footnote{ISO: https://www.iso.org}          & Assortment of International Standards including for design and development of systems with humans in the loop      \\
JSP Standards \citep{jsp}         & Joint Service Publication standards are UK governmental standards and are used in the defence sector and elsewhere \\
MIL 1472 \citep{milstd1472}              & Design criteria for human engineering                                                                              \\
NATO Guidelines \citep{nato}       & NATO Architecture Framework dictates design processes and guidelines for military and business use                 \\
None                   & No standards considered during design                                                                              \\
UX \citep{iso9241}                    & Standards pertaining to user experience, eg. ISO 9241                                                          \\       \hline
\end{tabular}}
\caption{\label{tab:standards} Codes for Standards based on qualitative analysis of existing HRI design approaches}
\end{sidewaystable*}

\begin{sidewaystable*}[t]
\resizebox{0.97\linewidth}{!}
{
\rowcolors{2}{white}{lightgray!80!white!30}
\begin{tabular}{p{0.17\linewidth} | l | p{0.75\linewidth}}
\textbf{Human Behaviour}   & \textbf{Code} & \textbf{Explanation}\\
\hline
Boredom                    & Individual State                   & Boredom decreases attentiveness, increases reaction times and the likelihood of mistakes.  \\

Calm                       & Individual State                   & A calm user may respond in a measured and accurate way. Conflicted users may respond in either a hurried or delayed manner, decreasing accuracy or increasing time.  \\

Distraction                & Individual State                   & Level of attentiveness to the task decreases or increases reaction times. \citep{daddario2019} \\

Fatigue                    & Individual State                   & Fatigue negatively impacts user reaction times and decision making. \citep{guo2016}\\

Fear                       & Individual State                   & Users may be scared of the system they’re interacting with, specifically if there is an element of automation involved.\\

Happy Path                 & Individual State                   & Positive behaviour resulting from interactions with the machine occurring as expected. Decreased likelihood of mistakes, behaviour remains “on task” etc.\\

Pressure                   & Individual State                   & People under pressure react in many ways including, but not limited to, being hyper vigilant and responding quickly, or skipping steps in a process to reach a goal faster. \\

Task-Oriented              & Individual State                   & Human actions being tailored towards the achieving of a goal, their actions don’t deviate from the path to achieve that goal \\

Trust                      & Individual State                   & Greater trust could result in expectations of the system doing more than it is capable of and missing system errors \citep{lochner2023}\\

Unhappy Path               & Individual State                   & Negative system behaviour, due to interactions with the machine not occurring as expected, results in increased frustration and increased likelihood of mistakes \\

User Perception            & Individual State                   & How a human perceives the product changes how they react. If a product is perceived as safe then there’s a higher likelihood of expected behaviour being followed.\\

Curious                    & Individual Trait                   & Humans are curious creatures and will tend to press new buttons or try out new functionality without necessarily having training or understanding of that functionality. \citep{kidd2015}\\

Trained User               & Individual Trait                   & The human being fully trained to use the system in the predefined way means they’re less likely to be unpredictable. \\

Unpredictable              & Individual Trait                   & Humans make decisions that are unpredictable. \citep{cziko1989}\\

Convention                 & Environmental                      & Designs based on the “conventional” method for achieving a goal, based on regulations or societal and historical expectations. \\

Culture                    & Environmental                      & Good safety culture results in humans being more attentive to the system and fewer mistakes made \citep{hsl}\\

Ergonomics                 & Environmental                      & Physiological principles for design. \citep{salvendy2021handbook}\\

Future-Proofing            & Environmental                      & Consideration for future users and the possible changes in their behaviour, ie. how to ensure that the design will withstand the passage of time with relation to users.\\

Safety                     & Environmental                      & System safety is a primary concern for many designers, and for some users.\\

Usability                  & Environmental                      & UX principles for design. \footnote{https://lawsofux.com}
    \\ \hline
\end{tabular}
}
\caption{\label{tab:behaviours} Codes for Human Behaviours based on qualitative analysis of existing HRI design approaches}
\end{sidewaystable*}




%
\end{appendices}


\bibliography{references,espfor}

@ARTICLE{Mal08,
  author = {F.~Mallet},
  title = {{C}lock constraint specification language: specifying clock constraints with {UML}/{MARTE}},
  journal = {Innovations in Systems and Software Engineering},
  year = {2008},
  volume = {4},
  number = {3},
  pages = {309-314},
}

@ARTICLE{Mur89,
  author={T.~Murata},
  title={{Petri Nets: Properties, Analysis and Applications}},
  journal={Proceedings of the IEEE},
  volume={77},
  year={1989},
  pages={541-580},
  number={4},
}

@BOOK{WD96,
  title = {"Using Z - Specification, Refinement, and Proof"},
  publisher = {Prentice-Hall},
  year = {1996},
  address = {Upper Saddle River, NJ},
  author = {J.~C.~P.~Woodcock and J.~Davies}
}

@inproceedings{baresi2014,
author = {Baresi, Luciano and Pourhashem Kallehbasti, Mohammad Mehdi and Rossi, Matteo},
year = {2014},
month = {06},
pages = {},
title = {Flexible Modular Formalization of UML Sequence Diagrams},
booktitle = {2nd FME Workshop on Formal Methods in Software Engineering, FormaliSE 2014 - Proceedings},
doi = {10.1145/2593489.2593492}
}

@article{graw2004,
title = {Transformation and Verification of Executable UML Models},
journal = {Electronic Notes in Theoretical Computer Science},
volume = {101},
pages = {3-24},
year = {2004},
note = {Proceedings of the Workshop on the Compositional Verification of UML Models (CVUML)},
issn = {1571-0661},
doi = {https://doi.org/10.1016/j.entcs.2004.09.006},
url = {https://www.sciencedirect.com/science/article/pii/S1571066104051059},
author = {Günter Graw and Peter Herrmann}
}

@misc{haga2022,
author = {Haga, Steve adn Ma, Wei-Ming and Chao, William S.},
year = {2022},
month = {06},
pages = {},
title = {Inconsistency Checking of UML Sequence Diagrams and State Machines Using the Structure-Behavior Coalescence Method}
}

@misc{HendryData, 
title={Human-Robot Interaction Industrial Design and Verification Practices}, 
url={osf.io/6ge9w}, 
DOI={10.17605/OSF.IO/6GE9W}, 
publisher={OSF}, 
author={Hendry, Holly and Cavalcanti, Ana and McCall, Cade and Chattington, Mark}, 
year={2026}, 
note={[dataset]},
month={4} 
}

@inbook{huzar2012,
author = {Huzar, Zbigniew and Walkowiak, Anita},
year = {2012},
month = {04},
pages = {},
title = {Specification and Validation of Real-Time Systems Using UML Sequence Diagrams},
volume = {86},
isbn = {978-953-51-0510-7},
journal = {Przeglad Elektrotechniczny},
doi = {10.5772/38015}
}

@article{swain2010test,
  title={Test case generation based on use case and sequence diagram},
  author={Swain, Santosh Kumar and Mohapatra, Durga Prasad and Mall, Rajib},
  journal={International Journal of Software Engineering},
  volume={3},
  number={2},
  pages={21--52},
  year={2010}
}

@inproceedings{gaeta2015,
author = {Gaeta, Jes\'{u}s Padilla and Czarnecki, Krzysztof},
title = {Modeling aerospace systems product lines in SysML},
year = {2015},
isbn = {9781450336130},
publisher = {Association for Computing Machinery},
address = {New York, NY, USA},
url = {https://doi.org/10.1145/2791060.2791104},
doi = {10.1145/2791060.2791104},
booktitle = {Proceedings of the 19th International Conference on Software Product Line},
pages = {293–302},
numpages = {10},
location = {Nashville, Tennessee},
series = {SPLC '15}
}

@misc{stripe,
    url = "https://docs.stripe.com/payments/bank-transfers/accept-a-payment?locale=en-GB",
    note = "Accessed on 10 March 2026",
    title = "Accept a bank transfer",
    author = "Stripe"
}

@inproceedings{Carroll1999,
author = {Carroll, John M.},
title = {Five Reasons for Scenario-Based Design},
year = {1999},
isbn = {0769500013},
publisher = {IEEE Computer Society},
address = {USA},
booktitle = {Proceedings of the Thirty-Second Annual Hawaii International Conference on System Sciences-Volume 3 - Volume 3},
pages = {3051},
series = {HICSS '99}
}

@misc{ionos,
title = {{How to create Sequence Diagrams}},
author = {{IONOS editorial team}},
year = {2023},
url = {https://www.ionos.co.uk/digitalguide/websites/web-development/sequence-diagram/}
}

@misc{mathworks,
title = {{Model Complex Interactions Using Fragments in Sequence Diagrams
}},
author = {{MATLAB Help Center}},
year = {2025},
url = {https://www.mathworks.com/help/systemcomposer/ug/sequence-diagram-fragments-for-message-ordering.html\#mw_cbc7e222-133c-4eef-9242-1472b336252f}
}

@misc{osorg,
    title={SequenceDiagram.org},
    author={{NoSpareTime AB}},
    year={2014},
    url = {https://sequencediagram.org/}
}

@article{JAPS2021187,
title = {SAVE: Security \& safety by model-based systems engineering on the example of automotive industry},
journal = {Procedia CIRP},
volume = {100},
pages = {187-192},
year = {2021},
note = {31st CIRP Design Conference 2021 (CIRP Design 2021)},
issn = {2212-8271},
doi = {https://doi.org/10.1016/j.procir.2021.05.053},
url = {https://www.sciencedirect.com/science/article/pii/S2212827121005163},
author = {Sergej Japs and Harald Anacker and Roman Dumitrescu}
}

@InProceedings{jan2026,
author="Peleska, Jan
and Br{\"u}ning, Felix
and Haxthausen, Anne E.
and Huang, Wen-ling",
editor="Cavalcanti, Ana
and Foster, Simon
and Richardson, Robert",
title="Scenario-Based System Testing for Distributed Robotics Applications",
booktitle="Towards Autonomous Robotic Systems",
year="2026",
publisher="Springer Nature Switzerland",
address="Cham",
pages="310--337",
isbn="978-3-032-01486-3"
}

@article{bs86112,
  title={Robots and robotic devices, guide to the ethical design and application of robots and robotic systems},
  author={BS8611, B},
  journal={British Standards Institute},
  year={2016}
}

@inproceedings{morikawa2018transformation,
  title={Transformation Method from Scenario to Sequence Diagram.},
  author={Morikawa, Yousuke and Omori, Takayuki and Ohnishi, Atsushi},
  booktitle={KMIS},
  pages={134--141},
  year={2018}
}

@InProceedings{hammal2006,
author="Hammal, Youcef",
editor="Najm, Elie
and Pradat-Peyre, Jean-Fran{\c{c}}ois
and Donzeau-Gouge, V{\'e}ronique Vigui{\'e}",
title="Branching Time Semantics for UML 2.0 Sequence Diagrams",
booktitle="Formal Techniques for Networked and Distributed Systems - FORTE 2006",
year="2006",
publisher="Springer Berlin Heidelberg",
address="Berlin, Heidelberg",
pages="259--274",
isbn="978-3-540-46220-0"
}

@article{baresi2017,
author = {Baresi, Luciano and Morzenti, Angelo and Motta, Alfredo and K., Mohammad Mehdi Pourhashem and Rossi, Matteo},
title = {A Logic-Based Approach for the Verification of UML Timed Models},
year = {2017},
issue_date = {April 2017},
publisher = {Association for Computing Machinery},
address = {New York, NY, USA},
volume = {26},
number = {2},
issn = {1049-331X},
url = {https://doi.org/10.1145/3106411},
doi = {10.1145/3106411},
journal = {ACM Trans. Softw. Eng. Methodol.},
month = sep,
articleno = {7},
numpages = {47}
}

@inproceedings{jeng2002,
author = {Jeng, Muder and Lu, WeiZhao},
year = {2002},
month = {01},
pages = {3175-3180},
title = {Extension of UML and Its Conversion to Petri Nets for Semiconductor Manufacturing Modeling.},
booktitle={IEEE International Conference on Robotics and Automation (ICRA'02)},
volume = {3},
doi = {10.1109/ROBOT.2002.1013715}
}

@article{hermann2000,
title = {A framework for modeling transfer protocols},
journal = {Computer Networks},
volume = {34},
number = {2},
pages = {317-337},
year = {2000},
issn = {1389-1286},
doi = {https://doi.org/10.1016/S1389-1286(00)00089-X},
url = {https://www.sciencedirect.com/science/article/pii/S138912860000089X},
author = {Peter Herrmann and Heiko Krumm}
}

@article{alashqar2021,
author = {Alashqar, Abdelkareem},
year = {2021},
month = {01},
pages = {1},
title = {AUTOMATIC GENERATION OF UML DIAGRAMS FROM SCENARIO-BASED USER REQUIREMENTS},
journal = {Jordanian Journal of Computers and Information Technology},
doi = {10.5455/jjcit.71-1616087318}
}

@inproceedings{meryem2015,
author = {Meryem, Elallaoui and Nafil, Khalid and Touahni, Raja},
year = {2015},
month = {10},
pages = {1-6},
title = {Automatic generation of UML sequence diagrams from user stories in Scrum process},
doi = {10.1109/SITA.2015.7358415},
booktitle={2015 10th International Conference on Intelligent Systems: Theories and Application (SITA)}
}

@ARTICLE{iso15066,
  author={{ISO/TS 299}},
  journal={ISO/TS 15066:2016}, 
  title={{ISO International Standard - Robots and robotic devices — Collaborative robots}}, 
  year={2016},
  pages={1-33},
  url={https://www.iso.org/standard/62996.html}
}

@article{lawrence2025,
author = {Lawrence, Steven and Jouaiti, Melanie and Hoey, Jesse and Nehaniv, Chrystopher L. and Dautenhahn, Kerstin},
title = {The Role of Social Norms in Human–Robot Interaction: A Systematic Review},
year = {2025},
issue_date = {June 2025},
publisher = {Association for Computing Machinery},
address = {New York, NY, USA},
volume = {14},
number = {3},
url = {https://doi.org/10.1145/3722120},
doi = {10.1145/3722120},
journal = {J. Hum.-Robot Interact.},
month = jun,
articleno = {56},
numpages = {44}
}

@inproceedings{wei2008,
author = {Chen, Wei},
title = {Dimensions of subjectivity in natural language},
year = {2008},
publisher = {Association for Computational Linguistics},
address = {USA},
booktitle = {Proceedings of the 46th Annual Meeting of the Association for Computational Linguistics on Human Language Technologies: Short Papers},
pages = {13–16},
numpages = {4},
location = {Columbus, Ohio},
series = {HLT-Short '08}
}

@techreport{Cook2017,
  author = {Steve Cook and Conrad Bock and Pete Rivett and Tom Rutt and Ed Seidewitz and Bran Selic and Doug Tolbert},
  title = {Unified Modeling Language ({UML}) Version 2.5.1},
  institution = {Object Management Group ({OMG})},
  type = {Standard},
  month = Dec,
  year = {2017},
  url = {https://www.omg.org/spec/UML/2.5.1}
}

@INPROCEEDINGS{umber2011,
  author={Umber, Ashfa and Bajwa, Imran Sarwar},
  booktitle={2011 Sixth International Conference on Digital Information Management}, 
  title={Minimizing ambiguity in natural language software requirements specification}, 
  year={2011},
  volume={},
  number={},
  pages={102-107},
  doi={10.1109/ICDIM.2011.6093363}}

@article{mich2004,
author = {Mich, Luisa and Franch, Mariangela and Novi Inverardi, Pier Luigi},
year = {2004},
month = {01},
pages = {40-56},
title = {Market Research for Requirements Analysis Using Linguistic Tools},
volume = {9},
journal = {Requirements Engineering},
doi = {10.1007/s00766-003-0179-8}
}

@misc{caavlos,
    Author={{Civil Aviation Authority}},
    Title={{CAP 722H: Unmanned Aircraft Systems: Specific Category Operations - Pre-defined Risk Assessment Requirements, Guidance \& Policy}},
    year = {2025},
    URL = {https://www.caa.co.uk/our-work/publications/documents/content/cap-722h/},
    note =  {Version Date: 09-Apr-2024}
}

@misc{mw:subjectivity,
  author = {Merriam-Webster},
  title = {Definition of Subjectivity},
  howpublished = {\emph{Merriam-Webster.com Dictionary}},
  year = {n.d.},
  url = {https://www.merriam-webster.com/dictionary/subjectivity},
  note = {Accessed: 2026-04-16}
}

@Article{alyami2023,
    author={Alyami, A. and Pileggi, S. F. and Sohaib, O. and Hawryszkiewycz, I.},
    title = {Seamless transformation from use case to sequence diagrams},
    journal={PeerJ. Computer science},
    volume={9:e1444},
    doi={https://doi.org/10.7717/peerj-cs.1444},
    year={2023}
}

@inproceedings{jahan2024,
author = {Jahan, Munima and Hassan, Mohammad and Golpayegani, Reza and Ranjbaran, Golshid and Roy, Chanchal and Roy, Banani and Schneider, Kevin},
year = {2024},
month = {09},
pages = {138-148},
title = {Automated Derivation of UML Sequence Diagrams from User Stories: Unleashing the Power of Generative AI vs. a Rule-Based Approach},
booktitle={MODELS '24: ACM/IEEE 27th International Conference on Model Driven Engineering Languages and Systems},
doi = {10.1145/3640310.3674081}
}

@ARTICLE{tornatzky1982,
  author={Tornatzky, Louis G. and Klein, Katherine J.},
  journal={IEEE Transactions on Engineering Management}, 
  title={Innovation characteristics and innovation adoption-implementation: A meta-analysis of findings}, 
  year={1982},
  volume={EM-29},
  number={1},
  pages={28-45},
  doi={10.1109/TEM.1982.6447463}}

@article{knut2017,
title = {The impact of standards and regulation on innovation in uncertain markets},
journal = {Research Policy},
volume = {46},
number = {1},
pages = {249-264},
year = {2017},
issn = {0048-7333},
doi = {https://doi.org/10.1016/j.respol.2016.11.003},
url = {https://www.sciencedirect.com/science/article/pii/S0048733316301743},
author = {Knut Blind and Sören S. Petersen and Cesare A.F. Riillo}
}

@article{fife2024,
author = {Stephen T. Fife and Jacob D. Gossner},
title ={Deductive Qualitative Analysis: Evaluating, Expanding, and Refining Theory},
journal = {International Journal of Qualitative Methods},
volume = {23},
number = {},
pages = {16094069241244856},
year = {2024},
doi = {10.1177/16094069241244856},
URL = { https://doi.org/10.1177/16094069241244856},
eprint = { https://doi.org/10.1177/16094069241244856}
}

@article{lano2009,
    author = "Lano, K",
    title = "A compositional semantics of UML-RSDS",
    journal = "Software System Model",
    volume = "8",
    doi = "https://doi.org/10.1007/s10270-007-0064-x",
    pages = "85-116",
    year = "2009" 
}

@article{askarpour2021,
author = {Askarpour, Mehrnoosh and Lestingi, Livia and Longoni, Samuele and Iannacci, Niccol\`{o} and Rossi, Matteo and Vicentini, Federico},
title = {Formally-based Model-Driven Development of Collaborative Robotic Applications},
year = {2021},
issue_date = {Jul 2021},
publisher = {Kluwer Academic Publishers},
address = {USA},
volume = {102},
number = {3},
issn = {0921-0296},
url = {https://doi.org/10.1007/s10846-021-01386-2},
doi = {10.1007/s10846-021-01386-2},
journal = {J. Intell. Robotics Syst.},
month = jul,
numpages = {26}
}

@misc{zot,
author={{Politecnico di Milano}},
year={2012}, 
title={The Zot Satisfiability Checker}, 
url={https://code.google.com/archive/p/zot/}
}

@article{guo2016,
author={Guo, M. and Li, S. and Wang, L. and Chai, M. and Chen, F. and Wei, Y.},
year={2016},
title={Research on the Relationship between Reaction Ability and Mental State for Online Assessment of Driving Fatigue},
journal={International journal of environmental research and public health},
volume={13},
issue={12},
pages={1174},
doi={https://doi.org/10.3390/ijerph13121174}
}

@inproceedings{dinatale1994,
  author={Di Natale, Francesco and Stankovic, Aleksandar},
  booktitle={1994 Proceedings Real-Time Systems Symposium}, 
  title={Dynamic end-to-end guarantees in distributed real time systems}, 
  year={1994},
  volume={},
  number={},
  pages={216-227},
  doi={10.1109/REAL.1994.342714}
}

@article{thimbleby1994,
author = {Thimbleby, Harold},
title = {Formulating Usability},
year = {1994},
issue_date = {April 1994},
publisher = {Association for Computing Machinery},
address = {New York, NY, USA},
volume = {26},
number = {2},
issn = {0736-6906},
doi = {10.1145/198125.198145},
journal = {SIGCHI Bull.},
month = {04},
pages = {59–64},
numpages = {6}
}

@article{watson2017,
author = {Watson, Michael and Rusnock, Christina and Colombi, John and Miller, Michael},
year = {2017},
month = {04},
pages = {},
title = {Human-Centered Design Using System Modeling Language},
volume = {11},
journal = {Journal of Cognitive Engineering and Decision Making},
doi = {10.1177/1555343417705255}
}

@article{graler2021,
title = {Integrating human factors in the model based development of cyber-physical production systems},
journal = {Procedia CIRP},
volume = {100},
pages = {518-523},
year = {2021},
note = {31st CIRP Design Conference 2021 (CIRP Design 2021)},
issn = {2212-8271},
doi = {https://doi.org/10.1016/j.procir.2021.05.113},
url = {https://www.sciencedirect.com/science/article/pii/S2212827121005850},
author = {Iris Gräßler and Dominik Wiechel and Daniel Roesmann}
}

@inproceedings{guiochet2005,
author = {Guiochet, J\'er\'emie and Motet, Gilles and Baron, Claude and Boy, Guy},
series = {IFIP International Federation for Information Processing},
volume = {152},
editor ={Johnson, C.W. and Palanque, P.}, 
booktitle={Human Error, Safety and Systems Development},

publisher= {Springer}, 
address = {Boston, MA.} , 
doi = {10.1007/1-4020-8153-7\_12},
year = {2004},
month = {01},
pages = {},
title = {Toward a Human-Centered Uml for Risk Analysis}
}

@article{lu2014,
author = {Lu, Lunjin and Kim, Dae-Kyoo},
title = {Required Behavior of Sequence Diagrams: Semantics and Conformance},
year = {2014},
issue_date = {March 2014},
publisher = {Association for Computing Machinery},
address = {New York, NY, USA},
volume = {23},
number = {2},
issn = {1049-331X},
url = {https://doi.org/10.1145/2523108},
doi = {10.1145/2523108},
journal = {ACM Trans. Softw. Eng. Methodol.},
month = {04},
articleno = {15},
numpages = {28}
}

@inproceedings{pfister2014,
author = {Pfister, Fran\c{c}ois and Huchard, Marianne and Nebut, Cl\'{e}mentine},
title = {A Framework for Concurrent Design of Metamodels and Diagrams},
year = {2014},
isbn = {9789897580284},
publisher = {SCITEPRESS - Science and Technology Publications, Lda},
address = {Setubal, PRT},

doi = {10.5220/0004895202980306},
booktitle = {Proceedings of the 16th International Conference on Enterprise Information Systems - Volume 2},
pages = {298–306},
numpages = {9},
location = {Lisbon, Portugal},
series = {ICEIS 2014}
}

@article{hennink2022,
title = {Sample sizes for saturation in qualitative research: A systematic review of empirical tests},
journal = {Social Science \& Medicine},
volume = {292},
pages = {114523},
year = {2022},
issn = {0277-9536},
doi = {https://doi.org/10.1016/j.socscimed.2021.114523},
url = {https://www.sciencedirect.com/science/article/pii/S0277953621008558},
author = {Monique Hennink and Bonnie N. Kaiser}
}

@inproceedings{petrausch2016,
series = {Lecture Notes in Computer Science},
issn = {0302-9743},
pages = {67-74},
volume = {9758},
publisher = {Springer International Publishing},
booktitle = {Computers Helping People with Special Needs},
isbn = {9783319412634},
year = {2016},
title = {Guidelines for Accessible Textual UML Modeling Notations},
copyright = {Springer International Publishing Switzerland 2016},
language = {eng},
address = {Cham},
author = {Petrausch, Vanessa and Seifermann, Stephan and Müller, Karin}
}

@article{myers1990,
title = {Taxonomies of visual programming and program visualization},
journal = {Journal of Visual Languages \& Computing},
volume = {1},
number = {1},
pages = {97-123},
year = {1990},
issn = {1045-926X},
doi = {10.1016/S1045-926X(05)80036-9},
url = {https://www.sciencedirect.com/science/article/pii/S1045926X05800369},
author = {Brad A. Myers}
}

@article{petre1995,
author = {Petre, Marian},
title = {Why Looking Isn't Always Seeing: Readership Skills and Graphical Programming},
year = {1995},
issue_date = {June 1995},
publisher = {Association for Computing Machinery},
address = {New York, NY, USA},
volume = {38},
number = {6},
issn = {0001-0782},
doi = {10.1145/203241.203251},
journal = {Commun. ACM},
month = {06},
pages = {33–44},
numpages = {12}
}

@inproceedings{green1990, 
    author = {Green, T. R. G.}, 
    title = {Cognitive Dimensions of Notations}, 
    year = {1990}, 
    isbn = {0521384303}, 
    publisher = {Cambridge University Press}, 
    address = {USA}, 
    booktitle = {Proceedings of the Fifth Conference of the British Computer Society, Human-Computer Interaction Specialist Group on People and Computers V}, 
    pages = {443–460}, 
    numpages = {18}, 
    location = {Univ. of Nottingham} 
}

@article{blackwell2001,
author = {Blackwell, A. and Britton, C. and Cox, Anna and Green, Thomas and Gurr, C.A. and Kadoda, Gada and Kutar, Maria and Loomes, Martin and Nehaniv, Chrystopher and Petre, Marian and Roast, C.R. and Roe, Chris and Wong, A. and Young, R.},
year = {2001},
month = {01},
pages = {325-341},
title = {Cognitive Dimensions of Notations: Design Tools for Cognitive Technology},
isbn = {978-3-540-42406-2},
journal = {Cognitive Technology 2001},
doi = {10.1007/3-540-44617-6\_31}, 
publisher = {Springer}, 
location = {Berlin, Heidelberg}
}

@article{lima2009,
author = {Lima, Vitor and Talhi, Chamseddine and Mouheb, Djedjiga and Debbabi, Mourad and Wang, Lingyu and Pourzandi, Makan},
year = {2009},
month = {10},
pages = {143-160},
title = {Formal Verification and Validation of UML 2.0 Sequence Diagrams using Source and Destination of Messages},
volume = {254},
journal = {Electr. Notes Theor. Comput. Sci.},
doi = {10.1016/j.entcs.2009.09.064}
}

@InProceedings{jacobs2015,
author="Jacobs, Jaco
and Simpson, Andrew",
editor="Canal, Carlos
and Idani, Akram",
title="On a Process Algebraic Representation of Sequence Diagrams",
booktitle="Software Engineering and Formal Methods",
year="2015",
publisher="Springer International Publishing",
address="Cham",
pages="71--85",
isbn="978-3-319-15201-1"
}

@phdthesis{santos2015,
  author = {Santos, Luciana Brasil Rebelo dos},
  title = {A methodology to apply formal verification to UML-based software},
  school = {Instituto Nacional de Pesquisas Espaciais},
  year = {2015}
}

@article{zafar2016,
author = {Zafar, Nazir},
year = {2016},
month = {02},
pages = {},
title = {Formal Specification and Verification of Few Combined Fragments of UML Sequence Diagram},
volume = {41},
journal = {Arabian Journal for Science and Engineering},
doi = {10.1007/s13369-015-1999-9}
}

@article{minhas2015,
author = {Minhas, Nasir Mehmood and Qazi, Asad and Shahzadi, Sidra and Ghafoor, Shumaila},
year = {2015},
month = {09},
pages = {372-383},
title = {An Integration of UML Sequence Diagram with Formal Specification Methods— A Formal Solution Based on Z},
volume = {8},
journal = {Journal of Software Engineering and Applications},
doi = {10.4236/jsea.2015.88037}
}

@article{cunha2011,
author = {Cunha, E and Custodio, Mac and Rocha, Herbert and Barreto, Raimundo},
year = {2011},
month = {11},
journal = {2011 Brazilian Symposium on Computing System Engineering},
pages = {},
title = {Formal Verification of UML Sequence Diagrams in the Embedded Systems Context},
doi = {10.1109/SBESC.2011.18}
}

@inproceedings{chen2020,
  author={Chen, Xiaohong and Mallet, Frédéric and Liu, Xiaoshan},
  booktitle={2020 International Symposium on Theoretical Aspects of Software Engineering (TASE)}, 
  title={Formally Verifying Sequence Diagrams for Safety Critical Systems}, 
  year={2020},
  volume={},
  number={},
  pages={217-224},
  doi={10.1109/TASE49443.2020.00037}
}

@inproceedings{Shen2011,
  title={A Logical Framework for Sequence Diagram with Combined Fragments},
  author={Hui Shen and Mark Robinson and Jianwei Niu},
  year={2011}
}

@inproceedings{chen2011,
  author={Chen, Zhang and Zhenhua, Duan},
  booktitle={2011 Fifth International Conference on Secure Software Integration and Reliability Improvement - Companion}, 
  title={Specification and Verification of UML2.0 Sequence Diagrams Using Event Deterministic Finite Automata}, 
  year={2011},
  volume={},
  number={},
  pages={41-46},
  doi={10.1109/SSIRI-C.2011.17}
}

@inproceedings{saputra2014,
  author={Saputra, Aditya Bagoesr and Basuki, Thomas Anung and Tirtawangsa, Jimmy},
  booktitle={2014 International Conference of Advanced Informatics: Concept, Theory and Application (ICAICTA)}, 
  title={Transformation of UML 2.0 sequence diagram into Coloured Petri Nets}, 
  year={2014},
  volume={},
  number={},
  pages={243-248},
  doi={10.1109/ICAICTA.2014.7005948}
}

@book{
  international2010iaea,
  title={Development and Application of Level 1 Probabilistic Safety Assessment for Nuclear Power Plants}, author = {INTERNATIONAL ATOMIC ENERGY AGENCY},
  series={Specific Safety Guides},
  number={SSG-3},
  year={2010},
  isbn={978-92-0-114509-3},
  url={https://www.iaea.org/publications/8235/development-and-application-of-level-1-probabilistic-safety-assessment-for-nuclear-power-plants},
  publisher={INTERNATIONAL ATOMIC ENERGY AGENCY},
  address={Vienna}
}

@inproceedings{grosu2005,
author = {Grosu, Radu and Smolka, Scott},
year = {2005},
month = {07},
pages = {6- 14},
title = {Safety-Liveness Semantics for UML 2.0 Sequence Diagrams},
isbn = {0-7695-2363-3},
doi = {10.1109/ACSD.2005.31}
}

@misc{msvisio,
  author = {{Microsoft Corporation}},
  title = {Microsoft Visio},
  year={2024},
  url = {https://products.office.com/en/visio/flowchart-software}
}

@misc{Mermaid,
    author = {Sveidqvist, Knut},
    title = {Mermaid},
    year={2024},
    url = {https://mermaid.js.org/}
}

@InProceedings{cwat,
    author={Jenkins, Daniel P. and Stanton, Neville A. and Salmon, Paul M. and Walker, Guy H. and Young, Mark S. and Whitworth, Ian and Farmilo, Andy and Hone, Geoffrey},
    editor={Harris, Don},
    title={The Development of a Cognitive Work Analysis Tool},
    booktitle={Engineering Psychology and Cognitive Ergonomics},
    year={2007},
    publisher={Springer Berlin Heidelberg},
    address={Berlin, Heidelberg},
    pages={504--511},
    isbn={978-3-540-73331-7}
}

@misc{doors,
    author = {IBM},
    title = {Engineering Requirements Management DOORS},
    year={2024},
    url = {https://www.ibm.com/products/requirements-management}
}

@misc{enterprisearchitect,
    author = {{Sparx Systems}},
    title = {Enterprise Architect},
    year={2024},
    url = {https://sparxsystems.com/products/ea/index.html}
}

@misc{googledocs,
    author = {Google},
    title = {Google Docs},
    year={2024},
    url = {https://www.google.co.uk/docs/about/}
}

@article{miyazawa2019,
author = {Miyazawa, Alvaro and Ribeiro, Pedro and Li, Wei and Cavalcanti, Ana and Timmis, Jon and Woodcock, Jim},
year = {2019},
month = {10},
pages = {1-53},
title = {RoboChart: modelling and verification of the functional behaviour of robotic applications},
volume = {18},
journal = {Software \& Systems Modeling},
doi = {10.1007/s10270-018-00710-z}
}

@article{kidd2015,
author = {Kidd, Celeste and Hayden, Benjamin},
year = {2015},
month = {11},
pages = {449-460},
title = {The Psychology and Neuroscience of Curiosity},
volume = {88},
journal = {Neuron},
doi = {10.1016/j.neuron.2015.09.010}
}

@article{daddario2019,
title = {The effect of cognitive distraction on perception-response time to unexpected abrupt and gradually onset roadway hazards},
journal = {Accident Analysis \& Prevention},
volume = {127},
pages = {177-185},
year = {2019},
issn = {0001-4575},
doi = {https://doi.org/10.1016/j.aap.2019.03.003},
url = {https://www.sciencedirect.com/science/article/pii/S0001457519303999},
author = {Pamela D'Addario and Birsen Donmez}
}

@book{salvendy2021handbook,
  title={Handbook of Human Factors and Ergonomics},
  author={Salvendy, G. and Karwowski, W.},
  isbn={9781119636083},
  url={https://books.google.co.uk/books?id=9B4uzgEACAAJ},
  year={2021},
  publisher={Wiley},
  address = {Hoboken, NJ}
}

@article{cziko1989,
 ISSN = {0013189X, 1935102X},
 URL = {http://www.jstor.org/stable/1174887},
 author = {Gary A. Cziko},
 journal = {Educational Researcher},
 number = {3},
 pages = {17--25},
 publisher = {[American Educational Research Association, Sage Publications, Inc.]},
 title = {Unpredictability and Indeterminism in Human Behavior: Arguments and Implications for Educational Research},
 urldate = {2023-08-13},
 volume = {18},
 year = {1989}
}

@Article{lochner2023,
author={Lochner, Martin
and Smilek, Daniel},
title={The uncertain advisor: trust, accuracy, and self-correction in an automated decision support system},
journal={Cognitive Processing},
year={2023},
month={02},
day={01},
volume={24},
number={1},
pages={95-106},
issn={1612-4790},
doi={10.1007/s10339-022-01113-1}
}

@inproceedings{ejnioui2013,
  author={Ejnioui, Abdel and Otero, Carlos E. and Qureshi, Abrar A.},
  booktitle={2013 IEEE Conference on Open Systems (ICOS)}, 
  title={Formal semantics of interactions in sequence diagrams for embedded software}, 
  year={2013},
  volume={},
  number={},
  pages={106-111},
  doi={10.1109/ICOS.2013.6735057}}

@inproceedings{zhang2016,
author = {Zhang, Min and Mallet, Frédéric and Zhu, Huibiao},
year = {2016},
month = {10},
pages = {433-449},
title = {An SMT-Based Approach to the Formal Analysis of MARTE/CCSL},
isbn = {978-3-319-47845-6},
doi = {10.1007/978-3-319-47846-3\_27}
}

@inproceedings{dan2010,
  author={Dan, Li},
  booktitle={2010 15th IEEE International Conference on Engineering of Complex Computer Systems}, 
  title={QVT Based Model Transformation from Sequence Diagram to CSP}, 
  year={2010},
  volume={},
  number={},
  pages={349-354},
  doi={10.1109/ICECCS.2010.47}}

@inproceedings{kaizu2013,
  title={Refinement and Verification of Sequence Diagrams Using the Process Algebra CSP},
  author={Kaizu, Tomohiro and Isobe, Yoshinao and Suzuki, Masato},
  year={2013}
}

@inproceedings{yin2011,
author = {Yin, Ling and Mallet, Frédéric and Liu, Jing},
year = {2011},
month = {04},
pages = {65-74},
title = {Verification of MARTE/CCSL time requirements in Promela/SPIN},
journal = {Proceedings - 2011 16th IEEE International Conference on Engineering of Complex Computer Systems, ICECCS 2011},
doi = {10.1109/ICECCS.2011.14}
}

@inproceedings{nascimento2009,
author = {Nascimento, Francisco Assis M. do and Silva Oliveira, Marcio F. do and Wagner, Fl\'{a}vio R.},
title = {Using MDE for the Formal Verification of Embedded Systems Modeled by UML Sequence Diagrams},
year = {2009},
isbn = {9781605587059},
publisher = {Association for Computing Machinery},
address = {New York, NY, USA},

doi = {10.1145/1601896.1601962},
booktitle = {Proceedings of the 22nd Annual Symposium on Integrated Circuits and System Design: Chip on the Dunes},
articleno = {51},
numpages = {6},
location = {Natal, Brazil},
series = {SBCCI '09}
}

@inproceedings{li2004,
author = {Li, Xiaoshan and Liu, Zhiming and Jifeng, H.},
year = {2004},
month = {02},
pages = {168- 177},
title = {A formal semantics of UML sequence diagram},
volume = {2004},
isbn = {0-7695-2089-8},
journal = {Proceedings of the Australian Software Engineering Conference, ASWEC},
doi = {10.1109/ASWEC.2004.1290469}
}

@article{braun2006,
author = {Braun, Virginia and Clarke, Victoria},
year = {2006},
month = {01},
pages = {77-101},
title = {Using thematic analysis in psychology},
volume = {3},
journal = {Qualitative Research in Psychology},
doi = {10.1191/1478088706qp063oa}
}

@ARTICLE{iso62366,
  author={IEC},
  journal={IEC 62366-1:2015}, 
  title={{IEC International Standard - Medical devices — Part 1: Application of usability engineering to medical devices}}, 
  year={2015},
  pages={1-96},
  url={https://www.iso.org/standard/63179.html}
}

@ARTICLE{iso20251,
  author={ISO},
  journal={ISO 20251:2016}, 
  title={{ISO International Standard - Textile floor coverings — Water impermeability test}}, 
  year={2016},
  pages={1-3},
  url={https://www.iso.org/standard/67422.html}
}

@ARTICLE{iso9241,
  author={ISO},
  journal={ISO 9241-210:2019}, 
  title={{ISO International Standard - Ergonomics of human-system interaction — Part 210: Human-centred design for interactive systems}}, 
  year={2019},
  pages={1-33},
  url={https://www.iso.org/standard/77520.html}
}

@ARTICLE{iso6385,
  author={ISO},
  journal={ISO 6385:2016}, 
  title={{ISO International Standard - Ergonomics principles in the design of work systems}}, 
  year={2016},
  pages={1-15},
  url={https://www.iso.org/standard/63785.html}
}

@ARTICLE{iso3407,
  author={ISO},
  journal={ISO 3407:1983}, 
  title={{ISO International Standard - Information processing — Information interchange on 3,81 mm (0.150 in) magnetic tape cassette at 4 cpmm (100 cpi), phase encoded at 63 ftpmm (1 600 ftpi)}}, 
  year={1983},
  pages={1-22},
  url={https://www.iso.org/standard/8711.html}
}

@ARTICLE{iso19505,
  author={ISO},
  journal={ISO/IEC 19505-2:2012(E)}, 
  title={{ISO/IEC 19505-2:2012 Information technology — Object Management Group Unified Modeling Language (OMG UML) — Part 2: Superstructure}}, 
  year={2012},
  url={https://www.iso.org/standard/52854.html}
}

@article{david2015,
author = {David, Alexandre and Larsen, Kim and Legay, Axel and Mikučionis, Marius and Poulsen, Danny},
year = {2015},
month = {01},
pages = {},
title = {Uppaal SMC tutorial},
volume = {17},
journal = {International Journal on Software Tools for Technology Transfer},
doi = {10.1007/s10009-014-0361-y}
}

@book{mcmillan1993,
  title={Symbolic Model Checking},
  author={McMillan, K.L.},
  isbn={9780792393801},
  lccn={93024859},
  series={CMU-CS},
  url={https://books.google.co.uk/books?id=AWpTAAAAMAAJ},
  year={1993},
  publisher={Kluwer Academic},
 address = {New York, NY}
}

@InProceedings{jensen1997,
author="Jensen, Kurt",
editor="Brinksma, Ed",
title="A brief introduction to coloured Petri Nets",
booktitle="Tools and Algorithms for the Construction and Analysis of Systems",
year="1997",
publisher="Springer Berlin Heidelberg",
address="Berlin, Heidelberg",
pages="203--208",
isbn="978-3-540-68519-7"
}

@book{holzmann2011,
author = {Holzmann, Gerard},
title = {The SPIN Model Checker: Primer and Reference Manual},
year = {2011},
isbn = {0321773713},
publisher = {Addison-Wesley Professional},
edition = {1st},
  address = {Boston, MA}
}

@InProceedings{cimatti2002,
  author =       {A. Cimatti and E. Clarke and E. Giunchiglia and F. Giunchiglia and M. Pistore and M. Roveri and R. Sebastiani and A. Tacchella},
  title =        {{NuSMV Version 2: An OpenSource Tool for Symbolic Model Checking}},
  booktitle =    {Proc. International Conference on Computer-Aided Verification (CAV 2002)},
  month = {July},
  year =         {2002},
  address =      {Copenhagen, Denmark},
  volume =       {2404},
  series =       {LNCS},
  publisher = {Springer}
}

@book{börger2003,
  title={Abstract State Machines: A Method for High-Level System Design and Analysis},
  author={B{\"o}rger, E. and St{\"a}rk, R.},
  isbn={9783540007029},
  lccn={2003050371},
  url={https://books.google.co.uk/books?id=Am43BAC06L8C},
  year={2003},
  publisher={Springer Berlin Heidelberg},
  address = {Berlin Heidelberg}
}

@ARTICLE{iso19514,
  author={ISO},
  journal={ISO/IEC 19514:2017}, 
  title={{ISO/IEC 19514:2017 Information technology — Object management group systems modeling language (OMG SysML)}}, 
  year={2017},
  url={https://www.iso.org/standard/65231.html}
}

@ARTICLE{iso15288,
  author={ISO},
  journal={ISO/IEC/IEEE 15288:2023(E)}, 
  title={{ISO/IEC/IEEE International Standard - Systems and software engineering--System life cycle processes}}, 
  year={2023},
  volume={},
  number={},
  pages={1-128},
  doi={10.1109/IEEESTD.2023.10123367}
}

@ARTICLE{iso12207,
  author={ISO},
  journal={ISO/IEC/IEEE 12207:2017(E) First edition 2017-11}, 
  title={{ISO/IEC/IEEE International Standard - Systems and software engineering -- Software life cycle processes}}, 
  year={2017},
  volume={},
  number={},
  pages={1-157},
  doi={10.1109/IEEESTD.2017.8100771}
}

@ARTICLE{iso17049,
  author={ISO},
  journal={ISO 17049:2013}, 
  title={{ISO International Standard - Accessible design — Application of braille on signage, equipment and appliances}}, 
  year={2013},
  volume={},
  number={},
  pages={1-8},
  url={https://www.iso.org/standard/58086.html}
}

@ARTICLE{iso30071,
  author={ISO},
  journal={ISO/IEC 30071-1:2019}, 
  title={{ISO/IEC International Standard - Information technology — Development of user interface accessibility — Part 1: Code of practice for creating accessible ICT products and services}}, 
  year={2019},
  volume={},
  number={},
  pages={1-50},
  url={https://www.iso.org/standard/70913.html}
}

@misc{astm,
Author={{American Society for Testing and Materials (ASTM)}},
Title={American Society for Testing and Materials (ASTM)},
Year={2023},
URL={https://www.partneresi.com/resources/glossary/american-society-testing-and-materials-astm/}
}

@misc{caa,
Author={{Civil Aviation Authority}},
Title={Civil Aviation Authority The UK's aviation regulator},
Year={2023},
URL={https://www.caa.co.uk}
}

@misc{defstan,
Author={{British Defense Standards (MODUK)}},
Title={DEF STAN 00-251: PART 0},
Year={2016},
Url={https://global.ihs.com/doc\_detail.cfm?document\_name=DEF\%20STAN\%2000\%2D251\%3A\%20PART\%200\&item\_s\_key=00670627}
}

@misc{gdpr,
Author={{intersoft consulting}},
Title={General Data Protection Regulation GDPR},
Year={2018},
Url={https://gdpr-info.eu}
}

@misc{iso,
Author={{International Organization for Standardization}},
Title={ISO},
Year={2023},
Url={https://www.iso.org}
}

@misc{jsp,
Author={{Ministry of Defence}},
Title={Joint Service Publication (JSP)},
Year={2021},
Url={https://www.gov.uk/government/collections/joint-service-publication-jsp}
}

@misc{nato,
Author={NATO},
Title={NATO Architecture Framework, Version 4},
Year={2022},
Url={https://www.nato.int/cps/en/natohq/topics\_157575.htm}
}

@book{milstd1472,
  title={MIL-STD-1472G Department of Defense Design Criteria Standard Human Engineering 11 January 2012},
  author={{Department of Defense Staff and Defense, U.S.G.D.}},
  isbn={9781478264071},
  url={https://books.google.co.uk/books?id=aKKEMAEACAAJ},
  year={2012},
  publisher={CreateSpace Independent Publishing Platform},
  address={Scotts Valley, CA}
}

@misc{iso45001,
  author={ISO},
  title={{ISO 45001 and related standards Occupational health and safety}}, 
  year={2023},
  url={https://www.iso.org/iso-45001-occupational-health-and-safety.html}
}

@article{ball2021,
title = {Sticky notes as a kind of design material: How sticky notes support design cognition and design collaboration},
journal = {Design Studies},
volume = {76},
pages = {101034},
year = {2021},
issn = {0142-694X},
doi = {https://doi.org/10.1016/j.destud.2021.101034},
url = {https://www.sciencedirect.com/science/article/pii/S0142694X21000454},
author = {Linden J. Ball and Bo T. Christensen and Kim Halskov}
}

@inbook{braun2012,
author = {Braun, Virginia and Clarke, Victoria},
year = {2012},
month = {01},
pages = {57-71},
title = {Thematic analysis.},
isbn = {978-1-4338-1003-9}
}

@misc{hsl,
title={Achieving Safety Culture Excellence},
author={{Health and Safety Laboratory UK}},
year={2024},
url={https://www.hsl.gov.uk/what-we-do/safety-culture}
}

@article{araujo2023,
author = {Araujo, Hugo and Mousavi, Mohammad Reza and Varshosaz, Mahsa},
title = {Testing, Validation, and Verification of Robotic and Autonomous Systems: A Systematic Review},
year = {2023},
issue_date = {March 2023},
publisher = {Association for Computing Machinery},
address = {New York, NY, USA},
volume = {32},
number = {2},
issn = {1049-331X},
doi = {10.1145/3542945},
journal = {ACM Trans. Softw. Eng. Methodol.},
month = {mar},
articleno = {51},
numpages = {61}
}

@INPROCEEDINGS{ozkaya2016,
  author={Ozkaya, Mert},
  booktitle={2016 4th International Conference on Model-Driven Engineering and Software Development (MODELSWARD)}, 
  title={What is software architecture to practitioners: A survey}, 
  year={2016},
  volume={},
  number={},
  pages={677-686},
  doi={}}

@INPROCEEDINGS{muram2016,
  author={Muram, Faiz UL and Tran, Huy and Zdun, Uwe},
  booktitle={2016 23rd Asia-Pacific Software Engineering Conference (APSEC)}, 
  title={A Model Checking Based Approach for Containment Checking of UML Sequence Diagrams}, 
  year={2016},
  volume={},
  number={},
  pages={73-80},
  doi={10.1109/APSEC.2016.021}}

@article{szutowski2019,
    author = {Dawid Szutowski, Aleksandra Szulczewska-Remi and Piotr Ratajczak},
    title = {Managing innovation processes in industrial sector. Qualitative study},
    journal = {Economic Research-Ekonomska Istraživanja},
    volume = {32},
    number = {1},
    pages = {282--300},
    year = {2019},
    publisher = {Routledge},
    doi = {10.1080/1331677X.2018.1553681}
}

@INPROCEEDINGS{hermann2016,
  author={Hermann, Mario and Pentek, Tobias and Otto, Boris},
  booktitle={2016 49th Hawaii International Conference on System Sciences (HICSS)}, 
  title={Design Principles for Industrie 4.0 Scenarios}, 
  year={2016},
  volume={},
  number={},
  pages={3928-3937},
  doi={10.1109/HICSS.2016.488}
}

@book{neuendorf2017,
  title={The Content Analysis Guidebook},
  author={Neuendorf, K.A.},
  isbn={9781412979474},
  lccn={2015044657},
  url={https://books.google.co.uk/books?id=nMA5DQAAQBAJ},
  year={2017},
  publisher={SAGE Publications}
}

@article{emad2023,
author = {Emad, Gholam Reza and Ghosh, Samrat},
year = {2023},
month = {04},
pages = {},
title = {Identifying essential skills and competencies towards building a training framework for future operators of autonomous ships: a qualitative study · Maritime education and training · MASS · Seafaring · Human-automation interaction · Industry 4.0 · Shipping 4.0},
volume = {22},
journal = {WMU Journal of Maritime Affairs},
doi = {10.1007/s13437-023-00310-9}
}

@article{fisher2021,
author = {Fisher, Michael and Mascardi, Viviana and Rozier, Kristin and Schlingloff, Bernd-Holger and Winikoff, Michael and Yorke-Smith, Neil},
year = {2021},
month = {04},
pages = {},
title = {Towards a framework for certification of reliable autonomous systems},
volume = {35},
journal = {Autonomous Agents and Multi-Agent Systems},
doi = {10.1007/s10458-020-09487-2}
}

\end{document}